\documentclass[
  sora,
  numberedsections,
  onecolumn
]{ruaarticle}

\usepackage{xspace}
\usepackage{amsfonts}
\usepackage{url}
\usepackage{algorithm}
\usepackage{algpseudocode}
\usepackage{float}

\setlist[itemize]{leftmargin=*}
\setlist[enumerate]{leftmargin=*}

\providecommand{\symbfit}[1]{\bm{#1}}

\newcommand{\methodname}{RoboForcing}

\definecolor{blanchedalmond}{rgb}{1.0, 0.92, 0.8}
\definecolor{carmine}{rgb}{0.59, 0.0, 0.09}
\definecolor{lightblue}{rgb}{0.22,0.45,0.70}%

\renewcommand{\mathbf}{\boldsymbol}

\makeatletter
\def\Ddots{\mathinner{\mkern1mu\raise\p@
\vbox{\kern7\p@\hbox{.}}\mkern2mu
\raise4\p@\hbox{.}\mkern2mu\raise7\p@\hbox{.}\mkern1mu}}
\makeatother

\definecolor{amaranth}{rgb}{0.9, 0.17, 0.31}
\definecolor{antiquebrass}{rgb}{0.8, 0.58, 0.46}
\definecolor{antiquefuchsia}{rgb}{0.57, 0.36, 0.51}
\definecolor{chromeyellow}{rgb}{0.31, 0.47, 0.26}

\newif\ifrevisionmarks
\revisionmarkstrue
\newcommand{\revisioncolor}{\ifrevisionmarks\color{red}\hypersetup{linkcolor=red,citecolor=red,urlcolor=red}\fi}
\DeclareRobustCommand{\re}[1]{{\ifmmode\else\leavevmode\fi\revisioncolor #1}}

\newcommand{\wu}[1]{{#1}}

\newcommand{\SJ}{Bi-SFT\xspace}
\newcommand{\CH}{Causal-TF\xspace}
\newcommand{\XB}{Causal-CD\xspace}
\newcommand{\DA}{Causal-DMD\xspace}
\newcommand{\sg}{\operatorname{sg}}

\definecolor{topgreen}{HTML}{D8F0B7}
\newcommand{\topcell}[1]{\cellcolor{topgreen}#1}

\newcommand{\figtext}[1]{{\microtypesetup{expansion=false}\sffamily\fontsize{8}{9.6}\selectfont #1}}
\newlength{\qw}
\newcommand{\qh}[1]{\makebox[0.2473\qw]{\figtext{#1}}}
\newcommand{\qg}{\hspace{0.00357\qw}}

\title{RoboForcing: Streaming Action-Conditioned World Models across Embodiments}
\runningtitle{RoboForcing: Streaming Action-Conditioned World Models across Embodiments}

\author[1*]{Runjia Qian}
\author[1*]{Yuhan Zhou}
\author[1,2*]{Fan Wu}
\author[1,2]{Jiaxing Li}
\author[1]{Fan Xie}
\author[1]{Zile Wang}
\author[1,3]{Guanjie Chen}
\author[1,4]{Kai Zou}
\author[1]{Yaokun Li}
\author[1,5]{Zidong Wang}
\author[1,5]{Jihai Zhang}
\author[1,2]{Yunyi Li}
\author[1,6]{Xingyu Lai}
\author[1]{Bolun Wang}
\author[1]{Zexiang Liu}
\author[1]{Yuzhong Wu}
\author[1]{Fei Kang}
\author[1]{Mengyin An}
\author[1]{Hua Xue}
\author[1]{Boyi Jiang}
\author[1]{Yaohui Wang}
\author[1\dagger]{Yang Liu}
\author[1\dagger]{Yangguang Li}

\affiliation[1]{Riemann Dynamics}
\affiliation[2]{NTU}
\affiliation[3]{SJTU}
\affiliation[4]{USTC}
\affiliation[5]{CUHK}
\affiliation[6]{THU}

\authornote{%
  \hspace{1.15em}$^{*}$Equal contribution.%
  \hspace{1.15em}$^{\dagger}$Corresponding author.%
}
\authorlinks{%
  \mbox{\ruawebicon\hspace{0.35em}\href{https://unia0735.github.io/roboforcing/}{Project page}}%
  \hspace{1.4em}%
}

\begin{abstract}

\wu{Action-conditioned video world models offer a promising approach to simulating physical interactions for embodied AI. 
To support applications such as policy learning, evaluation, and planning, these models need to learn from diverse sources of physical interactions, faithfully follow commanded actions, and efficiently generate future observations. 
However, learning from diverse sources is challenging due to differences in their action spaces and camera configurations.
\wu{We propose \methodname{}, a streaming action-conditioned video world model trained jointly on human and robot interaction videos.}
We represent both human and robot actions as 2D trajectories by projecting hand and gripper keypoints onto the image plane using per-frame camera poses.
We train a mixture-of-experts (MoE) diffusion transformer with 30B total parameters and 2.9B active parameters per token on 7,227 hours of videos. 
To enable efficient streaming generation, we combine block-causal training with consistency distillation, and further optimize the generator on its own rollouts using a higher-fidelity bidirectional model as the target distribution.
\wu{We evaluate video prediction across human and robot interactions and measure action controllability on an egocentric human video benchmark.}
Across 99 held-out cases spanning human and robot interactions, our distilled 4-step generator outperforms its 40-step causal teacher by a median of 0.45 dB in PSNR. 
On our benchmark for egocentric human video generation, \methodname{} outperforms Cosmos3 Nano and Super, reducing the median hand keypoint error by 67.4\% and 69.4\%, respectively.
}

\end{abstract}

\teaserfigure{%
\includegraphics[width=0.94\linewidth]{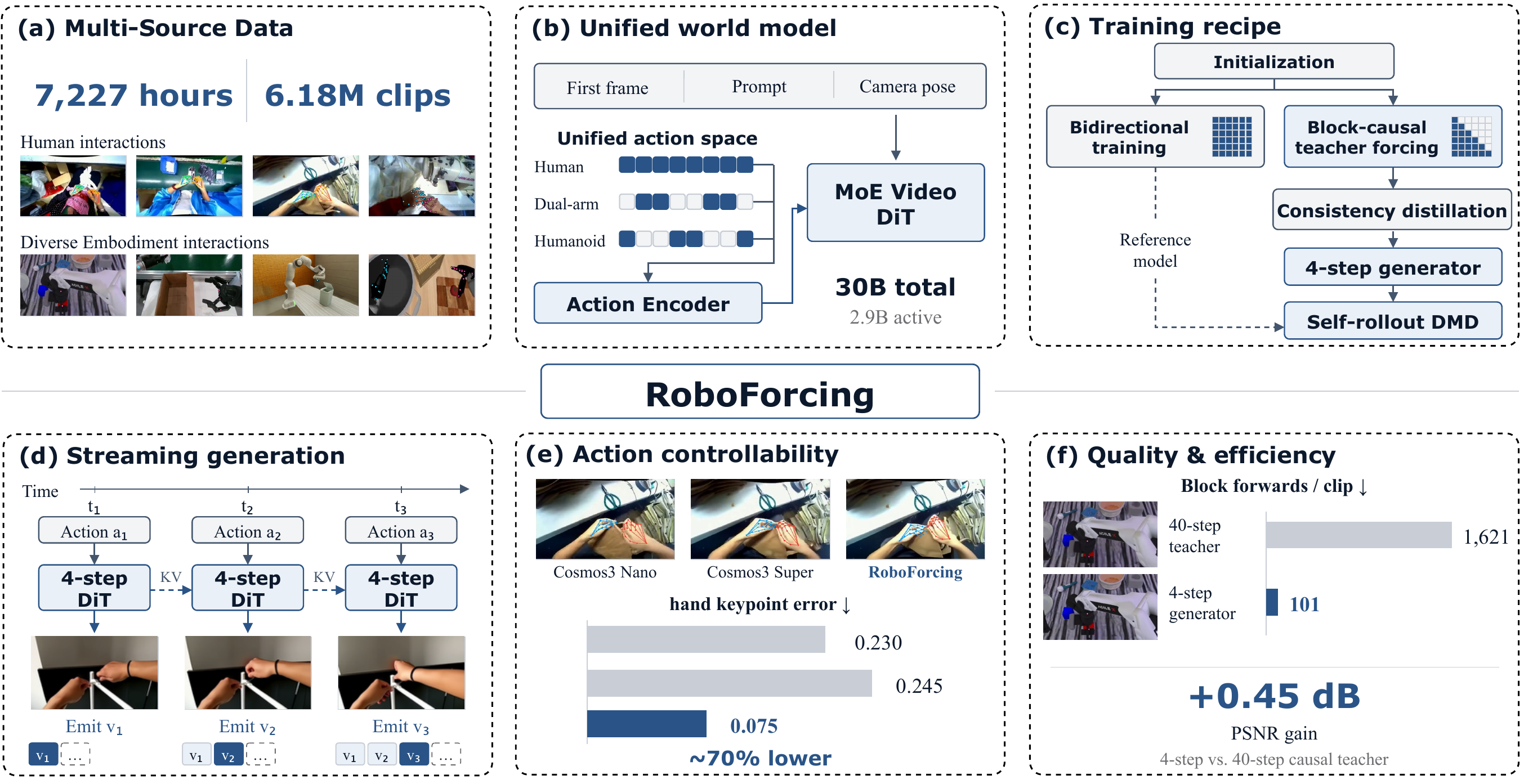}%
\captionof*{figure}{%
  \wu{\textbf{Overview of~\methodname{}.}
  (a, b) A unified MoE video DiT learns from 7,227 hours of human and robot interactions.
  (c, d) Consistency distillation and self-rollout DMD enable four-step causal generation with KV caching. (e, f) RoboForcing reduces hand keypoint error by approximately 70\% over Cosmos3 and achieves a 0.45 dB median PSNR gain over the 40-step teacher with 93.8\% fewer block forward passes.
  }
}%
}

\begin{document}

\maketitle


\section{Introduction}

\wu{Video generation models provide a way to predict the visual consequences of actions, with applications to policy evaluation, planning, and generating training experience~\citep{agarwal2025cosmos,cosmospolicy,gao2026dreamdojo}.}
However, building a video world model for these applications requires more than generating realistic videos. 
\wu{For real-world deployment, these models must accurately follow the specified actions and generate future observations with low latency.}

Scaling up the training of such models requires large and diverse collections of interaction videos from both human and robot sources.
While robot data provide direct action supervision, egocentric human videos capture a broader range of manipulation skills and physical interactions. 
However, their actions are defined in different spaces, making it difficult to learn a single action-conditioned model from both sources. 
\wu{A second challenge is efficient autoregressive generation: in a closed-loop application, subsequent actions may depend on previously generated observations.}
Converting these models into efficient autoregressive generators while preserving their predictive capabilities remains a key challenge.

To address these challenges, we introduce \methodname{}, a streaming action-conditioned video world model trained jointly on human and robot videos. 
To accommodate different embodiments and camera configurations, we adopt a unified 2D keypoint representation for human hands and robot grippers, together with explicit camera geometry~\citep{li2025prope}.
We train a mixture-of-experts diffusion transformer with 30B total parameters and 2.9B active parameters per token on 7,227 hours of videos. 
\wu{To enable streaming generation, we train a block-causal teacher from the same pretrained initialization as the bidirectional reference, and distill the teacher into a four-step generator through consistency distillation~\citep{yin2025causvid,huang2025self,song2023consistency}.}

\wu{On 99 held-out cases spanning human and robot interactions, the final four-step generator improves over its 40-step causal teacher by a median per-case gain of 0.45\,dB in full-frame PSNR. 
It uses 101 block forwards for an 81-frame clip, compared with 1,621 for the teacher. 
On our egocentric human benchmark, it reduces median hand keypoint prediction error by 67.4\% and 69.4\% relative to Cosmos3 Nano and Super. 
}

\wu{Our contributions can be summarized as follows:}
\begin{itemize}[leftmargin=*,itemsep=2pt,topsep=2pt]

    \item \wu{We introduce a shared action representation that combines 2D projections of hand and gripper keypoints with camera geometry, enabling joint learning from human and robot videos.}
    \item \wu{We propose \methodname{}, a 30B mixture-of-experts video world model trained on 7,227 hours of human and robot videos. Our training recipe combines block-causal training, consistency distillation, and self-rollout distribution matching to obtain a four-step causal generator for streaming video prediction.}
    \item \wu{We evaluate \methodname{} on human and robot video prediction benchmarks. On our egocentric human benchmark, \methodname{} reduces the median hand keypoint error by 67.4\% and 69.4\% compared with Cosmos3 Nano and Super, respectively.}

\end{itemize}

\wu{
\section{Related Work}
\label{sec:vg_related}

\subsection{Video World Models for Embodied Agents}
Video generation supports both visual planning and action-conditioned simulation. 
UniPi~\citep{du2023unipi} generates video plans from language goals and extracts executable actions, while UniSim~\citep{yang2023learning} learns interactive dynamics from heterogeneous data. Cosmos~\citep{agarwal2025cosmos} scales video world modeling for physical AI, and Cosmos~3~\citep{nvidia2026cosmos3} jointly models video, actions, and other modalities. 
Cosmos Policy~\citep{cosmospolicy} and DreamZero~\citep{dreamzero} connect video prediction with action generation for robot control. 
Human video provides another source of interaction experience: DreamDojo~\citep{gao2026dreamdojo} learns latent actions from human videos before adapting to target robots, while WorldBridge~\citep{cen2026worldbridge} combines robot trajectories and egocentric human data for joint video and action modeling. 
Recent Cosmos simulators also stream observations conditioned on camera and robot actions~\citep{nvidia2026interactiveworldsimulation}. 
Our report focuses on joint human--robot video prediction using shared projected keypoints and camera geometry, together with few-step autoregressive generation.

\subsection{Camera and Motion Conditioning}
Camera geometry and image-space motion provide complementary controls for video generation. 
MotionCtrl~\citep{wang2024motionctrl} conditions on camera poses and object trajectories, while CameraCtrl~\citep{he2024cameractrl} represents camera trajectories with per-pixel Pl\"ucker rays. 
Object motion can be specified through bounding-box constraints and tracklets, as in Boximator~\citep{wang2024boximator} and TrackDiffusion~\citep{li2025trackdiffusion}, or through image-space trajectories, as in DragNUWA~\citep{vgyin2023dragnuwa} and DragAnything~\citep{vgwu2024draganything}. 
IC-World~\citep{wu2026ic} uses in-context generation and reinforcement learning to improve geometric and motion consistency across videos of the same scene.
PRoPE~\citep{li2025prope} encodes camera intrinsics and extrinsics through relative projective transformations in attention. 
We combine this camera representation with spatially aligned heatmaps of projected hand and gripper keypoints, giving human and robot videos a shared action interface while retaining the geometry of each view.

\subsection{Autoregressive and Block-Causal Video Diffusion}
Streaming video generation requires temporal conditioning beyond jointly denoising a fixed clip. 
Diffusion Forcing~\citep{chen2024diffusion} assigns independent noise levels to sequence elements, while Rolling Diffusion~\citep{ruhe2024rolling} denoises a sliding window with higher noise toward the future. 
MAGI-1~\citep{teng2025magi} scales chunk-wise autoregressive video generation, and StreamDiT~\citep{kodaira2026streamdit} uses a moving buffer for streaming text-to-video generation. 
CausVid~\citep{yin2025causvid} distills a bidirectional model into a few-step autoregressive generator. 
Self Forcing~\citep{huang2025self} trains on the generator's own cached rollouts to reduce the mismatch between training and inference histories. 
Our block-causal teacher processes clean and noisy copies of a clip in one sequence, training all predicted chunks against ground-truth history in one forward pass.

\subsection{Few-Step Distillation}
Few-step diffusion models can be learned by compressing denoising trajectories or matching output distributions. 
Progressive distillation~\citep{vgsalimans2022progressive} repeatedly distills a teacher into a student requiring half as many sampling steps. 
Consistency models~\citep{song2023consistency} learn mappings from noisy states to a common trajectory endpoint, and latent consistency models~\citep{vgluo2023latent} extend this approach to latent-space image generation. 
Distribution matching distillation~\citep{yin2024one,yin2024improved} aligns the generator's output distribution with a pretrained diffusion model using real and generated-data scores. 
For autoregressive video, Causal Forcing~\citep{zhu2026causal} uses an autoregressive teacher for ODE initialization, and Causal Forcing++~\citep{zhao2026causalforcingplusplus} uses causal consistency distillation before self-rollout distribution matching.
Our training recipe follows this approach for joint human--robot video prediction: consistency distillation from a block-causal teacher initializes a four-step generator, which is then refined against a bidirectional model on its own rollouts.
}
\begin{figure}[t]
  \centering
  \includegraphics[width=\linewidth]{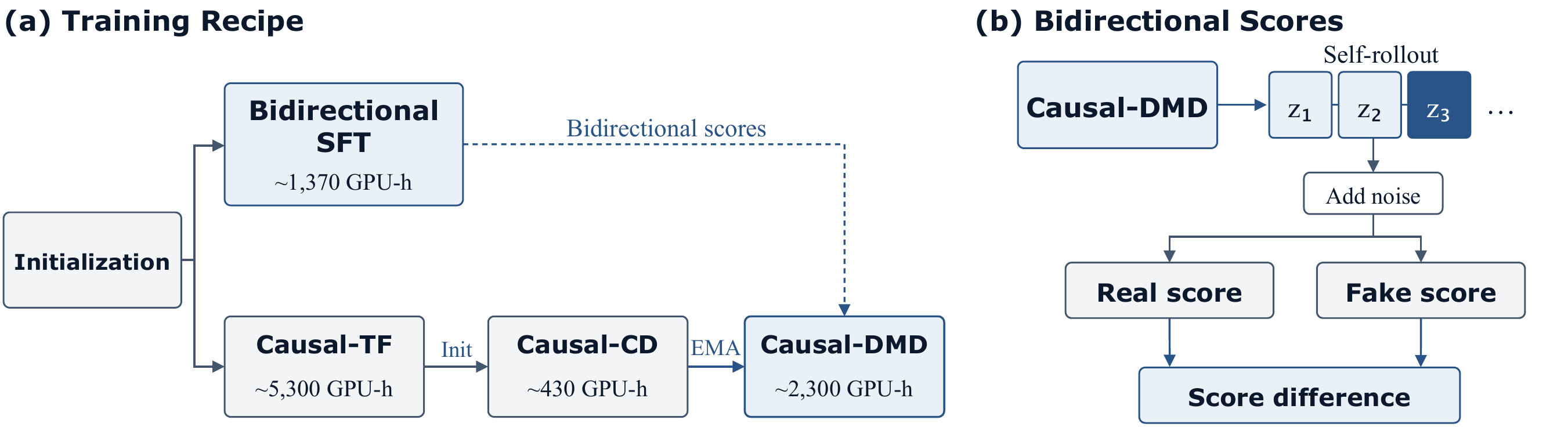}
  \caption{\wu{\textbf{Training recipe.} The bidirectional SFT model (\SJ) and the block-causal teacher forcing model (\CH) start from the same pretrained initialization. Consistency distillation trains \CH into a four-step student (\XB). Distribution matching then refines the student on its own rollouts to obtain \DA. The generator starts from the \XB EMA; the real score is the frozen \SJ, and the fake score is a trainable copy of \SJ.}}
  \label{fig:vg_pipeline}
\end{figure}

\section{Method}
\label{sec:vg_method}

Figure~\ref{fig:vg_pipeline} summarizes the recipe. Section~\ref{sec:vg_setup} defines the task, the latent chunks and the multi-view canvas. Section~\ref{sec:vg_cond} describes how actions enter the transformer. Sections~\ref{sec:vg_sft} to~\ref{sec:vg_distill} describe the three training stages. Section~\ref{sec:vg_inference} describes streaming inference.

\subsection{Problem Formulation}
\label{sec:vg_setup}

The model receives the first frame $I_0$, a scene caption $y$ and a 2D keypoint trajectory $u$. 
It also receives the camera parameters $\{K^{(v)}_m, W2C^{(v)}_m\}$ of every view $v$ at every latent time step $m$. 
From these conditions it generates the following 80 frames of an 81-frame clip at 24 fps (3.33 s). We collect the conditions as $c=(I_0, y, K, W2C, u)$.

\paragraph{Latent space and chunks.} A pretrained video VAE with 16 channels and $4\times$ temporal, $8\times$ spatial compression maps the clip to 21 latents $z_0,\dots,z_{20}$. The first latent $z_0$ encodes the first frame alone, and $z_m$ for $m\ge1$ covers pixel frames $4m-3$ to $4m$. A \emph{chunk} is one latent. The block-causal generator predicts $z_1,\dots,z_{20}$ one chunk at a time.

\paragraph{Multi-view canvas.} Embodiments with wrist cameras use a $416\times368$ three-view canvas. The head view ($416\times240$) is on top and two wrist views ($208\times128$ each) are below. All other data use a $416\times240$ head-only canvas (Figure~\ref{fig:vg_data}b). With a $1\times2\times2$ patch, one token covers $16\times16$ pixels. A chunk therefore has 390 or 598 tokens, and a clip has 8,190 or 12,558 video tokens.

\paragraph{Flow matching.} We train with flow matching~\citep{vglipman2023flow,liu2023flow}. For a data latent $z$ and noise $\epsilon\sim\mathcal N(0,I)$,
\begin{equation}
  x_\sigma=(1-\sigma)\,z+\sigma\,\epsilon,\qquad \sigma=\frac{3s}{1+2s},\quad s\sim U(0,1),
  \label{eq:vg_interp}
\end{equation}
and the network $v_\theta$ regresses the velocity $\epsilon-z$. The clean prediction is $\hat z_\theta(x_\sigma,\sigma,c)=x_\sigma-\sigma\,v_\theta(x_\sigma,\sigma,c)$.

\subsection{Embodiment-Agnostic Action Conditioning}
\label{sec:vg_cond}

\begin{figure}[t]
  \centering
  \includegraphics[width=\linewidth]{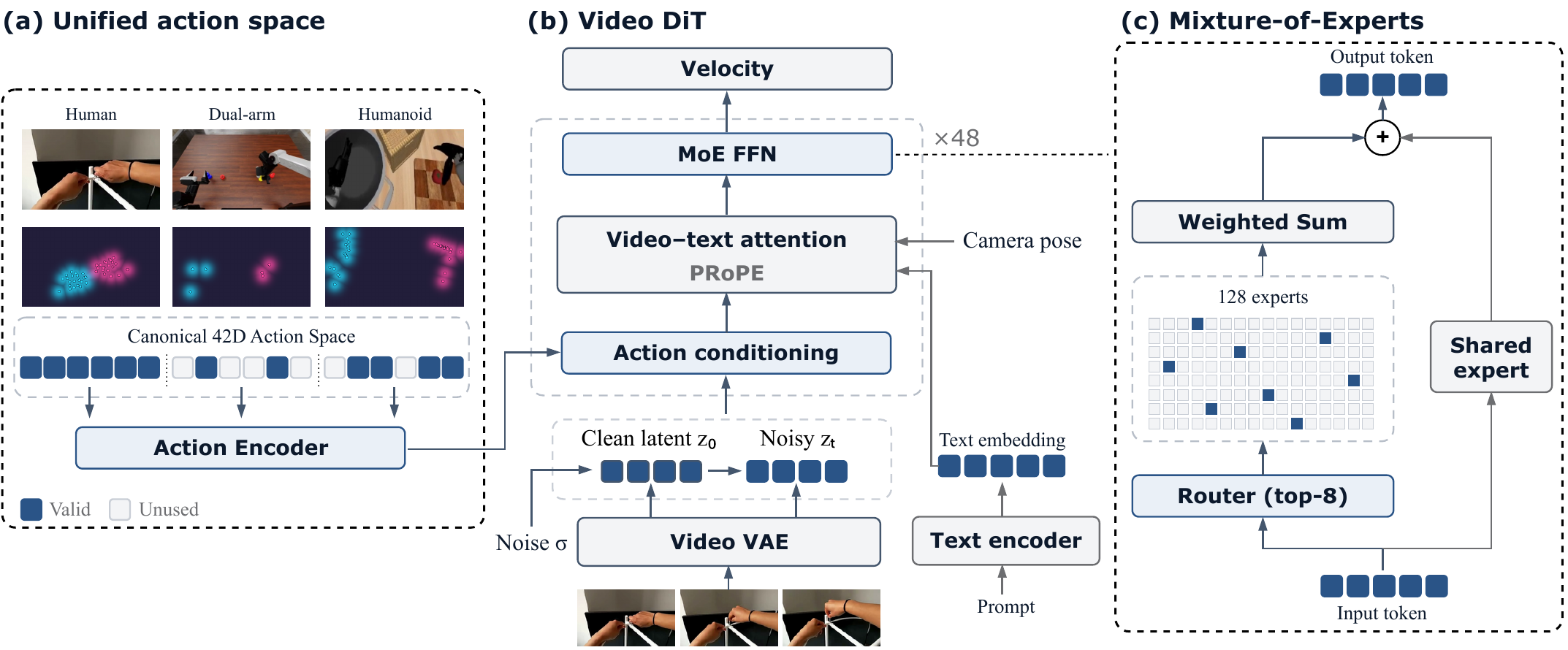}
  \caption{\wu{\textbf{Action conditioning and MoE architecture.} Human hands and robot grippers use a shared keypoint layout. 
  The action encoder uses an MLP, a zero-initialized projection $W_i$, and a gate $g$ to inject keypoint features into the video tokens before each transformer layer.
  PRoPE encodes camera geometry in attention.
  Each MoE layer routes a token to 8 of 128 experts and combines their outputs with a shared expert. The video DiT predicts the flow-matching velocity.}
  }
  \label{fig:vg_cond}
\end{figure}

\paragraph{Backbone.} The generator is a single-stream diffusion transformer~\citep{vgpeebles2023dit} with 48 layers, hidden size 2048, 16 heads of width 128, QK-Norm~\citep{vgdehghani2023scaling} and adaLN-single timestep modulation~\citep{vgchen2024pixartalpha}. Caption tokens from Qwen3-VL-4B~\citep{vgqwen3vl} (last-layer hidden states) and video tokens form one sequence for self-attention. The 3D RoPE~\citep{rope} uses 32, 48 and 48 dimensions for time, height and width. Every feed-forward block is a mixture-of-experts layer~\citep{vgdai2024deepseekmoe} with 128 routed experts (top-8), one shared expert and an expert width of 768. The model has 30.09B parameters, of which about 2.91B are active per token. Figure~\ref{fig:vg_cond} shows how the four conditions enter the network.

\paragraph{First frame and caption.} We keep the first latent $z_0$ clean ($\sigma=0$) during training and sampling and exclude it from the loss. After every sampling step we reset it to the encoded first frame. The caption is a JSON string with the scene description, the frame rate and the duration.

\paragraph{Camera geometry.} Each video token carries the projection $P=\tilde K\cdot W2C$ of its view at its latent time step. Here $\tilde K$ is the intrinsic matrix normalized to the pane of that view and lifted to $4\times4$. All pane boundaries lie on the 16-pixel token grid, so every token belongs to one view. Following PRoPE~\citep{li2025prope}, every attention layer applies, after RoPE and QK-Norm,
\begin{equation}
  \mathrm{Attn}_P(q,k,v)=P\,\mathrm{Attn}\big(P^{\top}q,\;P^{-1}k,\;P^{-1}v\big),
\end{equation}
so that the attention between two tokens depends on the relative projective transform between their cameras. Caption tokens use the identity.

Extrinsics are relative to the head camera at the first frame of the clip. The wrist camera poses come from forward kinematics or recorded end-effector poses, combined with hand-eye calibration. Some sources provide recorded wrist camera extrinsics directly. Head motion and end-effector motion therefore both reach the model as camera motion. The spatial RoPE coordinates of each view start at the top-left corner of its pane.

\begin{figure}[t]
  \centering
  \includegraphics[width=0.62\linewidth]{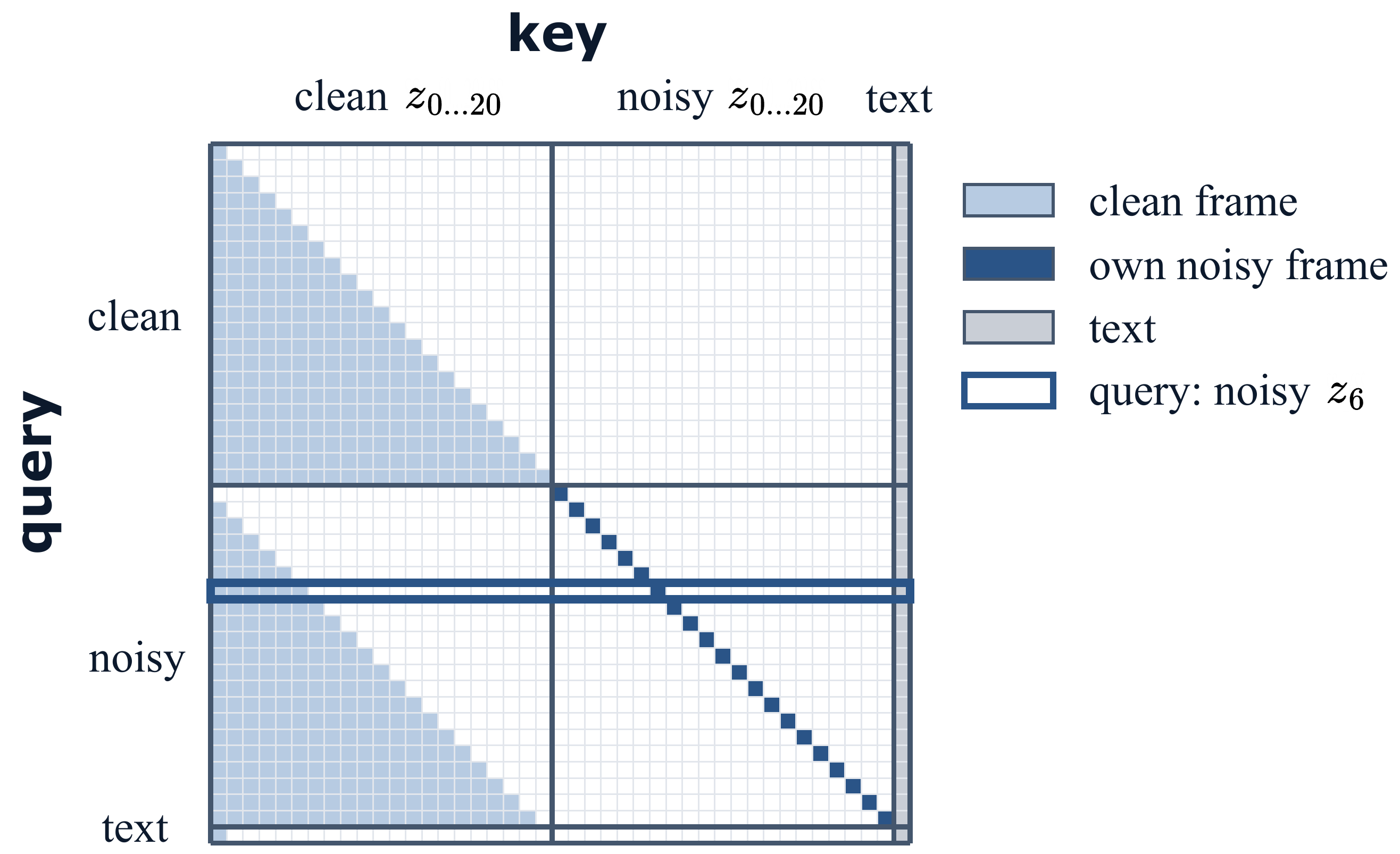}
  \caption{\wu{\textbf{Teacher-forcing attention mask}}, computed from the layout used in training. Each cell is one latent (390 or 598 tokens). A noisy latent attends to the clean latents before it, to itself and to the caption. A clean latent attends to the clean latents up to itself and to the caption. Caption tokens attend to the caption and the first frame. \wu{The highlighted row is the query of the noisy $z_6$.}}
  \label{fig:vg_mask}
\end{figure}

\paragraph{Keypoint heatmaps.} \wu{We represent human hands and robot grippers using a shared set of 42 keypoint slots, with 21 allocated to each side.} 
For human video the slots hold the MANO joints~\citep{vgromero2017mano}. For robots they hold the flange or an end-effector point and the two fingertips. Latent $z_m$ takes the keypoints $u_{m}$ of pixel frame $4m$. On the token grid, slot $j$ produces a Gaussian heatmap
\begin{equation}
  h_j(p)=\exp\!\Big(-\frac{\lVert p-u_{m,j}\rVert^2}{2}\Big),
\end{equation}
with $p$ and $u_{m,j}$ in token units, so the standard deviation is one token. Two further channels mark the hand region, $\mathbb 1[\max_j h_j(p)>0.1]$, and whether the frame carries keypoints, which gives a 44-dimensional feature $h(p)$.

An injector $f=\mathrm{MLP}(h)$ with widths $44\to256\to256$ and GELU updates the video tokens before every layer $i$,
\begin{equation}
  x\leftarrow x+g\odot W_i f,
  \label{eq:vg_inject}
\end{equation}
where the 48 projections $W_i$ start at zero. The injection therefore starts as an identity mapping of the pretrained network. The gate $g\in\{0,1\}$ marks whether keypoints are present. It is set per clip in the bidirectional model and per latent in the block-causal model. During training, each micro-batch disables the injection with probability 0.5, so the model also learns to generate from camera geometry alone. The injector uses $10\times$ the learning rate of the backbone.

\begin{figure}[t]
  \centering
  \includegraphics[width=\linewidth]{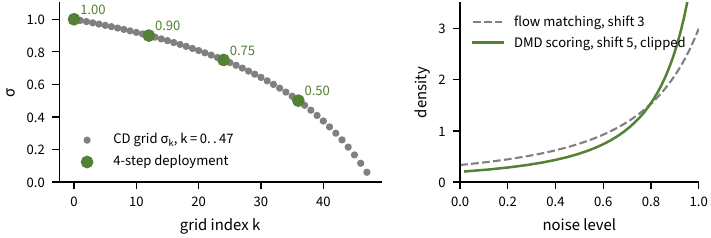}
  \caption{\textbf{Noise levels in distillation.} Left: the 48-point grid of consistency distillation and the four levels used by the distilled generator ($\sigma=1$, 0.9, 0.75, 0.5). Right: the density of the noise level in flow-matching training (shift 3) and in the scoring step of distribution matching distillation (shift 5, clipped to $[0.02,0.98]$).}
  \label{fig:vg_sigma}
\end{figure}

\subsection{Stage I: Bidirectional Training}
\label{sec:vg_sft}

The bidirectional model \SJ attends across all 21 latents and uses one noise level per clip. It minimizes the weighted flow-matching loss
\begin{equation}
  \mathcal L_{\mathrm{FM}}=\frac{1}{|z|}\sum w\odot\big\lVert v_\theta(x_\sigma,\sigma,c)-(\epsilon-z)\big\rVert^2,\qquad w=1+9\,M_{\mathrm{hand}},
  \label{eq:vg_fm}
\end{equation}
where $M_{\mathrm{hand}}$ marks the tokens whose keypoint heatmap maximum exceeds 0.1, so the hand region has ten times the weight. The timestep embedding and the modulation parameters stay frozen. With probability 0.3 per micro-batch, \SJ also trains a video-to-action task. In this task the video is clean and 81 action tokens follow it in the sequence. \SJ later serves as the real score and as the initialization of the fake score in Stage III.

\subsection{Stage II: Block-Causal Teacher Forcing}
\label{sec:vg_tf}

\wu{To obtain a block-causal generator from the common bidirectional initialization, we train it to predict each chunk from a clean history.} The sequence contains a clean copy $z^{c}_{0:20}$ and a noisy copy $x^{n}_{0:20}$ of the clip, followed by the caption tokens $T$. Both copies share the RoPE time coordinates and the PRoPE matrices. Attention follows the visibility sets
\begin{equation}
  \mathcal V(x^{n}_i)=\{z^{c}_j\}_{j<i}\cup\{x^{n}_i\}\cup T,\qquad
  \mathcal V(z^{c}_i)=\{z^{c}_j\}_{j\le i}\cup T,\qquad
  \mathcal V(T)=T\cup\{z^{c}_0\},
\end{equation}
shown in Figure~\ref{fig:vg_mask}. Each noisy latent draws its own noise level, and the loss of Eq.~\eqref{eq:vg_fm} applies to the noisy copy. One forward therefore trains all 20 predicted chunks against ground-truth history~\citep{chen2024diffusion,yin2025causvid}.

\CH starts from the same bidirectional initialization as \SJ. Its training passes through five configurations, and each configuration adds one change, in this order:
\begin{enumerate}[leftmargin=*,itemsep=1pt,topsep=2pt]
  \item separate spatial RoPE coordinates for each view,
  \item equal sampling weight for the twelve source groups,
  \item keypoint injection with dropout (the video-to-action task stops here),
  \item the data added in the last data round,
  \item hand visibility derived from the gripper keypoints.
\end{enumerate}
Each configuration resumes from the full state of the previous one (weights, optimizer and step counter). The five configurations total 22,000 steps.

\subsection{Stage III: Few-Step Distillation}
\label{sec:vg_distill}

\begin{algorithm}[t]
  \caption{\wu{Distribution matching distillation.}}
  \label{alg:vg_dmd}
  \small
  \begingroup
  \color{black}
  \begin{algorithmic}[1]

    \Require Generator $G_\theta$; frozen real model
    $v_\psi$ (\SJ); fake model $v_\phi$;
    generator EMA $\bar\theta$; Initial latent $z_0$; conditions $c$;
    predicted chunks $M$; iteration $n$; noise level $\symbfit{\sigma}=(1,0.9,0.75,0.5)$    

    \State Sample $k\sim\mathcal U\{0,1,2,3\}$
    \State Initialize $\mathcal C$ from $z_0$
    with a no-gradient forward at $\sigma=0$

    \For{$m=1,\ldots,M$}
      \Comment{rollout without gradients}
      \State Sample $u\sim\mathcal N(0,I)$

      \For{$j=0,\ldots,k-1$}
        \State $\hat z\gets
        G_\theta(u,\sigma_j,c_m,\mathcal C_{<m})$
        \State $u\gets
        (1-\sigma_{j+1})\hat z+\sigma_{j+1}\xi$,
        $\quad \xi\sim\mathcal N(0,I)$
      \EndFor

      \State $\bar u_m\gets u$ and $\bar z_m\gets G_\theta(u,\sigma_k,c_m,\mathcal C_{<m})$
      \State Append $\!\operatorname{KV}_\theta(\bar z_m,0,c_m,\mathcal C_{<m})$ to $\mathcal C$
    \EndFor

    \If{$n\bmod 5=0$}
      \State $x\gets
      \left[
        G_\theta(\bar u_m,\sigma_k,c_m,
        \sg(\mathcal C_{<m}))
      \right]_{m=1}^{M}$
      \Comment{joint forward with gradients}
    \Else
      \State $x\gets[\bar z_1;\ldots;\bar z_M]$
    \EndIf

    \State Sample $r\sim\mathcal U(0,1)$ and
    $\epsilon\sim\mathcal N(0,I)$
    \State $t\gets
    \operatorname{clip}\!\left(
      \frac{5r}{1+4r},0.02,0.98
    \right)$;
    $\quad x_t\gets(1-t)x+t\epsilon$

    \If{$n\bmod 5=0$}
      \State $\hat x_c\gets x_t-t\,v_\psi(x_t,t,c)$; $\hat x_u\gets x_t-t\,v_\psi(x_t,t,c_\varnothing)$; $\hat x_{\mathrm{fake}}\gets x_t-t\,v_\phi(x_t,t,c)$
      \State $\hat x_{\mathrm{real}}\gets
      \hat x_c+3(\hat x_c-\hat x_u)$
      \State $g\gets
      \dfrac{\hat x_{\mathrm{fake}}-\hat x_{\mathrm{real}}}
      {\operatorname{mean}
      \lvert x-\hat x_{\mathrm{real}}\rvert}$
      \State $y\gets x-g$
      \Comment{keep $y$ fixed during backpropagation}
      \State Update only $G_\theta$ with
      $\mathcal L_{\mathrm{DMD}}
      =\frac12\lVert x-y\rVert^2$
    \EndIf

    \State Update only $v_\phi$ with
    $\mathcal L_{\mathrm{fake}}
    =\lVert v_\phi(x_t,t,c)-(\epsilon-x)\rVert^2$
    \State If $n\ge200$, update
    $\bar\theta\gets0.99\bar\theta+0.01\theta$

  \end{algorithmic}
  \endgroup
\end{algorithm}

\begin{table}[t]
  \centering
  \caption{\textbf{Sampling cost per 81-frame clip.} A block forward processes the query tokens of one latent (390 or 598) against the key-value cache. Classifier-free guidance doubles the forwards per sampling step. Each of the 80 forwards of \SJ processes the whole clip.}
  \label{tab:vg_nfe}
  \small
  \setlength{\tabcolsep}{5pt}
  \begin{tabular}{@{}lllccc@{}}
    \toprule
    Model & Generation & Sampler & CFG & \shortstack{Forwards\\per chunk} & \shortstack{Forwards\\per clip} \\
    \midrule
    \SJ & whole clip & UniPC~\citep{vgzhao2023unipc}, 40 steps & 3 & n/a & 80 \\
    \CH & per latent & UniPC, 40 steps & 3 & 80 & $1+20\times(80+1)=1{,}621$ \\
    \XB & per latent & consistency, 4 steps & none & 4 & $1+20\times(4+1)=101$ \\
    \DA & per latent & consistency, 4 steps & none & 4 & $1+20\times(4+1)=101$ \\
    \bottomrule
  \end{tabular}
\end{table}

\paragraph{Consistency distillation.} We discretize the noise levels into the grid
\begin{equation}
  \sigma_k=\frac{3r_k}{1+2r_k},\qquad r_k=1-\frac{k}{48},\qquad k=0,\dots,47 .
\end{equation}
Each training step samples $k\in\{0,\dots,46\}$, shared by all latents. The frozen teacher \CH takes one Euler step with guidance scale 3,
\begin{equation}
  \tilde v=v_u+3\,(v_c-v_u),\qquad x_{k+1}=x_k-(\sigma_k-\sigma_{k+1})\,\tilde v ,
\end{equation}
where $v_c$ and $v_u$ are the conditional and unconditional velocities. The student learns to agree with the EMA network one step further along the trajectory,
\begin{equation}
  \mathcal L_{\mathrm{CD}}=\Big\lVert \hat z_\theta(x_k,\sigma_k)-\sg\big[\hat z_{\mathrm{EMA}}(x_{k+1},\sigma_{k+1})\big]\Big\rVert^2 ,
\end{equation}
on latents 1 to 20 with the hand weight of Eq.~\eqref{eq:vg_fm}.

Student, teacher and EMA network all start from \CH. The history is the ground-truth clean latents, and the EMA decay is 0.99. The resulting student \XB samples with the grid points $k=0,12,24,36$ ($\sigma=1$, 0.9, 0.75 and 0.5) without guidance.

\begin{figure}[t]
  \centering
  \includegraphics[width=\linewidth]{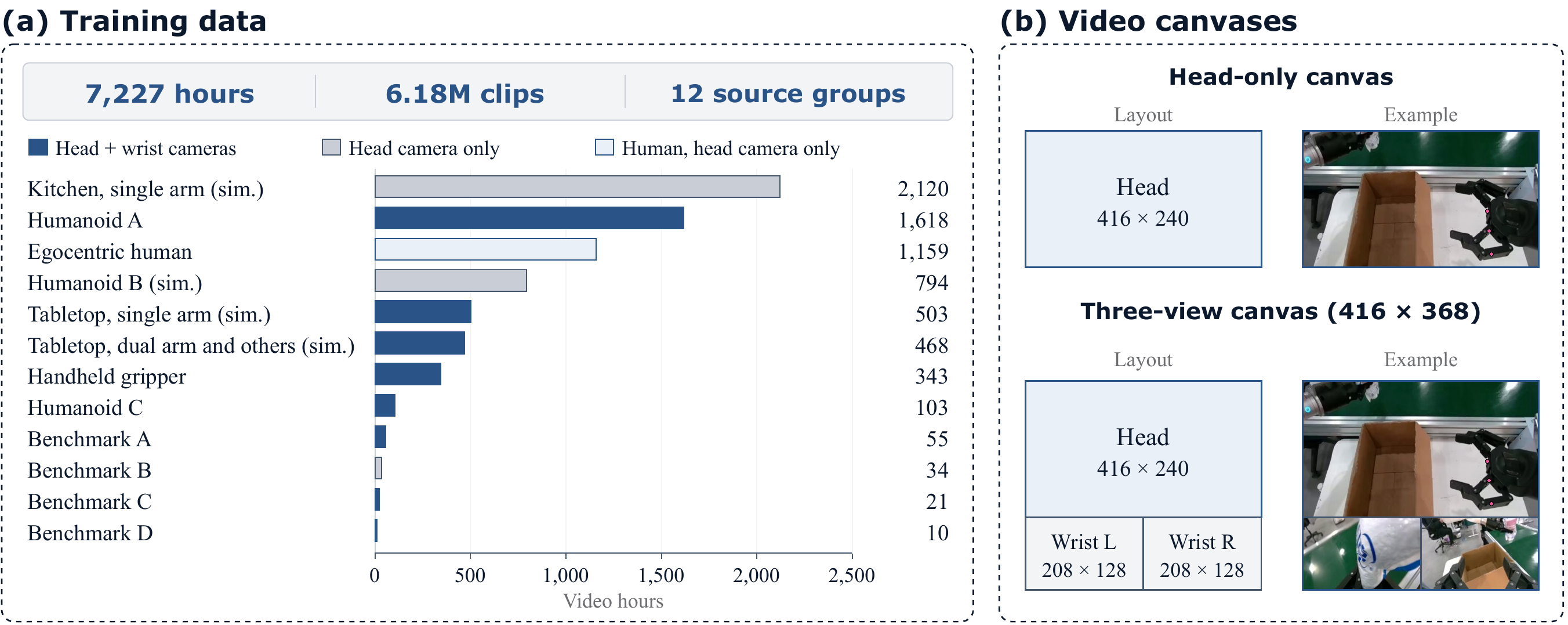}
  \caption{\wu{\textbf{Training data.} (a) Hours per source group in the training pool. Each of the twelve groups is sampled with probability $1/12$, and clips inside a group are weighted with temperature 0.5. (b) The two canvases, drawn to scale. Half of the training samples use each canvas. The three-view canvas takes its samples from clips with wrist cameras.}}
  \label{fig:vg_data}
\end{figure}

\paragraph{Distribution matching with a bidirectional critic.} Consistency distillation follows the causal teacher. The bidirectional model is the stronger of the two teachers (Table~\ref{tab:vg_main}). We therefore refine the student by distribution matching distillation~\citep{yin2024one,yin2024improved}, with \SJ as the real score and a trainable copy of \SJ as the fake score. The generator $G_\theta$ and its EMA start from the EMA weights of \XB. Generator, real score and fake score receive the same conditions $c$. 
Algorithm~\ref{alg:vg_dmd} summarizes the iteration.

We noise the generated clip $x$ to a single level $t=\frac{5s}{1+4s}$, $s\sim U(0,1)$, clipped to $[0.02,0.98]$, which gives $x_t$. The real score applies guidance to its clean prediction, $\hat x_{\mathrm{real}}=\hat x_c+3\,(\hat x_c-\hat x_u)$, and the fake score $\hat x_{\mathrm{fake}}$ uses none. The generator receives the normalized distribution matching gradient through a surrogate loss,
\begin{equation}
  g=\frac{\hat x_{\mathrm{fake}}(x_t)-\hat x_{\mathrm{real}}(x_t)}{\operatorname{mean}\lvert x-\hat x_{\mathrm{real}}(x_t)\rvert},\qquad
  \mathcal L_{\mathrm{DMD}}=\tfrac12\big\lVert x-\sg(x-g)\big\rVert^2 .
\end{equation}
\wu{Under the common convention $\hat x_{\mathrm{guided}}=\hat x_u+s(\hat x_c-\hat x_u)$, the real-score expression above has $s=4$, whereas the consistency teacher uses $s=3$.}
The fake score follows the generator distribution by flow-matching regression on detached generator samples. It updates every iteration, and the generator updates every fifth iteration~\citep{yin2024improved}. The generator EMA (decay 0.99) starts at iteration 200.

We take the generator after 900 iterations as \DA, our final model.

\subsection{Streaming Inference}
\label{sec:vg_inference}

At inference, the block-causal generator first prefills the keys and values of the first frame and the caption at $\sigma=0$. It then denoises each chunk with one latent as query against the cache. At each level the four-step sampler computes $\hat z=x-\sigma v$. It adds fresh noise to $\hat z$ to reach the next level of the grid at the first three steps and returns $\hat z$ at the last step. 
\wu{For the linear flow path of Eq.~\eqref{eq:vg_interp}, re-noising a clean estimate to a level $\sigma'$ has the form $x_{\sigma'}=(1-\sigma')\hat z+\sigma'\epsilon'$, with fresh $\epsilon'\sim\mathcal N(0,I)$.} 
One more forward at $\sigma=0$ writes a finished chunk into the cache. A clip therefore takes $1+20\times(4+1)=101$ block forwards with the distilled generators, $16\times$ fewer than the 1,621 of the causal teacher (Table~\ref{tab:vg_nfe}).
\wu{While pixel-level streaming additionally requires the VAE decoder to produce frames from the available latent prefix, \methodname{} can generate each latent chunk once its conditions are available, without waiting for conditions for later chunks.}

\begin{table}[t]
  \centering
  \caption{\textbf{Results on the 99 held-out cases.} Medians over cases, with the number of cases in parentheses. Higher is better for PSNR and lower is better for the keypoint error.}
  \label{tab:vg_main}
  \small
  \begin{tabular}{@{}lccccc@{}}
    \toprule
    Model & \shortstack{Forwards\\per chunk} & \shortstack{Full-frame\\PSNR (99)} & \shortstack{Dynamic\\PSNR (69)} & \shortstack{Hand\\PSNR (30)} & \shortstack{Keypoint\\error (30)} \\
    \midrule
    \SJ (bidirectional) & 80 per clip & \topcell{20.89} & \topcell{17.34} & 15.37 & 0.077 \\
    \CH (block-causal) & 80 & 19.56 & 15.36 & 14.93 & 0.086 \\
    \XB (4 steps) & 4 & 20.28 & 15.74 & \topcell{16.38} & 0.087 \\
    \DA (4 steps, ours) & 4 & 20.01 & 16.06 & 15.02 & \topcell{0.075} \\
    \bottomrule
  \end{tabular}
\end{table}

\begin{table}[t]
  \centering
  \caption{\wu{\textbf{Paired model comparisons.} The first three rows compare each model with the block-causal teacher \CH. Each result reports the median per-case difference and the number of cases on which the model is better. The final row gives the direct \DA versus \XB comparison.}}
  \label{tab:vg_delta}
  \small
  \begin{tabular}{@{}lcccc@{}}
    \toprule
    \wu{Method} & Full-frame PSNR & Dynamic PSNR & Hand PSNR & Keypoint error \\
    \midrule
    \SJ & $+1.24$ (86/99) & $+1.13$ (59/69) & $+0.73$ (25/30) & $-0.008$ (26/30) \\
    \XB & $+0.54$ (69/99) & $+0.40$ (47/69) & $+1.23$ (27/30) & $+0.001$ (13/30) \\
    \DA & $+0.45$ (63/99) & $+0.36$ (46/69) & $+0.75$ (22/30) & $-0.011$ (23/30) \\
    \midrule
    \wu{\DA vs.\ \XB} & \wu{$-0.28$ (42/99)} & \wu{$+0.18$ (40/69)} & \wu{$-0.68$ (6/30)} & \wu{$-0.006$ (23/30)} \\
    \bottomrule
  \end{tabular}
  \par\smallskip
\end{table}

\begin{figure}[!t]
  \centering
  \includegraphics[width=\linewidth]{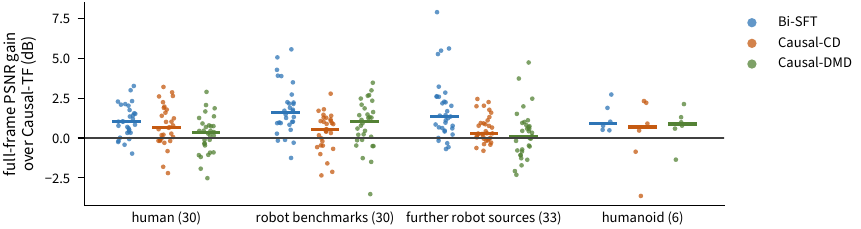}
  \caption{\textbf{Per-case full-frame PSNR gain over \CH}, by case group. Each dot is one case and each bar is the group median.}
  \label{fig:vg_dots}
\end{figure}

\section{Experiments}
\label{sec:vg_experiments}

\subsection{Experimental Setup}
\label{sec:vg_eval}

\paragraph{Training data.} The training pool contains 6.18M clips and 7,227 hours of video. Of these, 6,068 hours come from robots and 1,159 hours are egocentric human video. The pool has twelve source groups that cover simulated and real robots (single-arm, dual-arm and humanoid), a handheld gripper and human hands (Figure~\ref{fig:vg_data}a). Two simulated sources recorded at 20 fps are interpolated to 24 fps. Robot data are split by file hash with 2\% held out, and human data are split by source video.

\begin{table}[t]
  \centering
  \caption{\textbf{Full-frame PSNR by case group} (medians) and the per-case gain of \DA over \CH.}
  \label{tab:vg_groups}
  \small
  \begin{tabular}{@{}lccccc@{}}
    \toprule
    Group & \SJ & \CH & \XB & \DA & Gain of \DA \\
    \midrule
    Human (30) & 17.49 & 16.69 & 17.72 & 17.22 & $+0.32$ (18/30) \\
    Robot benchmarks (30) & 24.49 & 22.15 & 22.36 & 24.03 & $+1.03$ (22/30) \\
    Further robot sources (33) & 20.18 & 18.53 & 19.21 & 18.86 & $+0.11$ (18/33) \\
    Humanoid (6) & 21.51 & 20.06 & 21.67 & 21.20 & $+0.88$ (5/6) \\
    \bottomrule
  \end{tabular}
\end{table}

\begin{table}[t]
  \centering
  \caption{\textbf{Hand keypoint error on the 30 human cases} (median), with the number of cases on which \DA is lower. All models are evaluated on the same cases, frames and annotations. The earlier checkpoint refers to a version of our model without keypoint conditioning.}
  \label{tab:vg_cosmos_kp}
  \small
  \begin{tabular}{@{}lcc@{}}
    \toprule
    Model & Keypoint error & \DA lower \\
    \midrule
    Cosmos3 Nano & 0.230 & 30/30 \\
    Cosmos3 Super & 0.245 & 30/30 \\
    \wu{Earlier checkpoint, without keypoints} & 0.279 & n/a \\
    \SJ & 0.077 & 19/30 \\
    \DA (4 steps) & \topcell{0.075} & n/a \\
    \midrule
    \wu{WiLoR on ground truth (reference)} & 0.048 & n/a \\
    \bottomrule
  \end{tabular}
\end{table}

\begin{figure}[t]
  \centering
  \includegraphics[width=\linewidth]{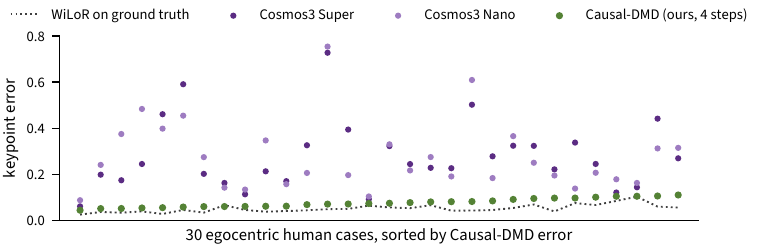}\\[4pt]
  \setlength{\qw}{0.955\linewidth}
  \setlength{\tabcolsep}{0pt}
  \begin{tabular}{@{}c@{\hspace{0.01\linewidth}}c@{}}
    & \qh{Ground truth}\qg\qh{\DA (ours)}\qg\qh{Cosmos3 Nano}\qg\qh{Cosmos3 Super} \\[1pt]
    \rotatebox{90}{\figtext{\makebox[0.143\qw]{case 1}}} & \includegraphics[width=\qw]{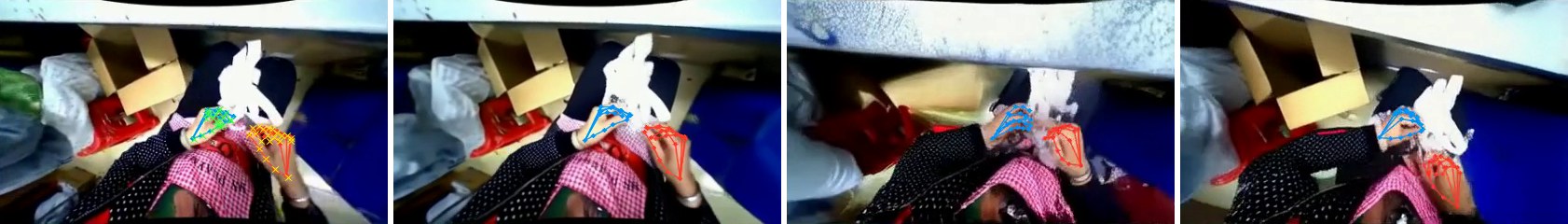} \\[1pt]
    \rotatebox{90}{\figtext{\makebox[0.143\qw]{case 2}}} & \includegraphics[width=\qw]{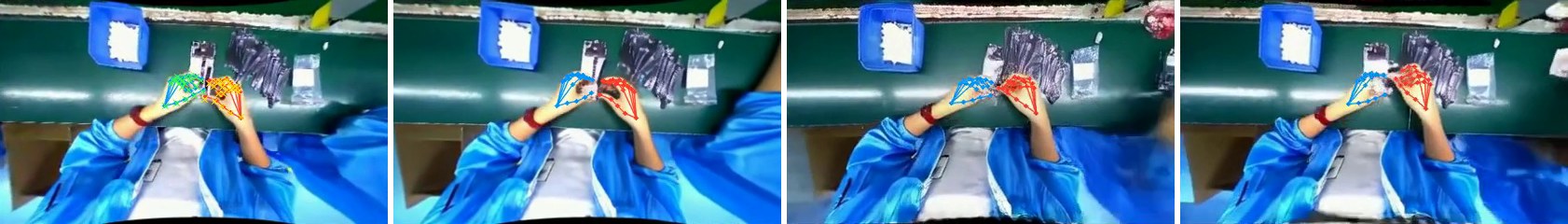} \\[1pt]
    \rotatebox{90}{\figtext{\makebox[0.143\qw]{case 4}}} & \includegraphics[width=\qw]{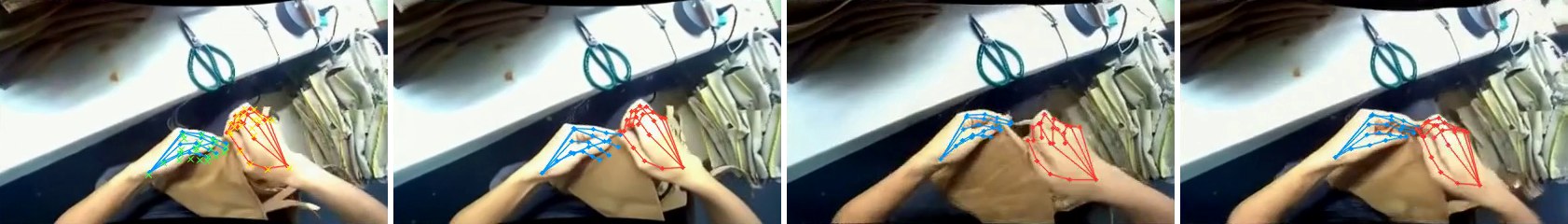} \\
  \end{tabular}
  \caption{\textbf{Hand keypoints compared with Cosmos3.} Top: per-case keypoint error on the 30 human cases, sorted by the error of \DA. The dotted line is WiLoR applied to the ground-truth video. Bottom: frame 42 of three cases. Skeletons are WiLoR detections on each video, and crosses in the ground-truth column mark the annotated keypoints.}
  \label{fig:vg_cosmos}
\end{figure}

\paragraph{Evaluation set.} We evaluate on 99 held-out cases in four groups:
\begin{itemize}[leftmargin=*,itemsep=1pt,topsep=2pt]
  \item \emph{human}: 30 egocentric clips from 30 recordings, held out at the recording level,
  \item \emph{robot benchmarks}: 30 clips, 10 from each of three benchmarks, taken from 13 held-out episodes,
  \item \emph{further robot sources}: 3 clips from each of 11 sources,
  \item \emph{humanoid}: 3 clips from each of two humanoid sources.
\end{itemize}
All robot-benchmark cases and 24 of the further-source cases use the three-view canvas. The clips, recordings and frame ranges of all these cases are held out from training. \wu{For each case, the four models of our training recipe receive the same conditioning inputs and random seeds.}

\paragraph{Metrics.} \emph{Full-frame PSNR} is $10\log_{10}(255^2/\mathrm{MSE})$, with the MSE over all 81 frames, the whole canvas and the three channels. \emph{Dynamic-region PSNR} (69 robot cases) takes the MSE of frames 4 to 80 over the moving pixels. A pixel counts as moving when its channel-mean absolute difference to the previous ground-truth frame exceeds the 80th percentile of the clip. This metric follows the implementation of the open-source Cosmos framework~\citep{agarwal2025cosmos}. \emph{Hand-region PSNR} (30 human cases) uses the 40 even frames 2 to 80 and the union of the ground-truth hand boxes enlarged by $1.25\times$.

\emph{Keypoint error} (30 human cases) measures whether the generated hands follow the commanded motion. We run WiLoR~\citep{vgpotamias2025wilor} on the generated video and match detected and ground-truth hands with the Hungarian algorithm. We then compute
\begin{equation}
  e=\frac{1}{21}\sum_{j=1}^{21}\frac{\lVert \hat u_j-u_j\rVert_2}{d_{\mathrm{box}}},
\end{equation}
where $d_{\mathrm{box}}$ is the diagonal of the ground-truth hand box, averaged over the same 40 frames. 
We report medians over cases. For paired comparisons we report the median of per-case differences and the number of cases on which a model is better. 

\paragraph{Baselines.} We compare the four models of our recipe: the bidirectional model \SJ, the block-causal teacher \CH, the consistency student \XB and the final model \DA. On the human cases we also compare with Cosmos3 Nano and Super~\wu{\citep{nvidia2026cosmos3}}.

\paragraph{Implementation details.} Stage I runs 3,000 steps on 32 GPUs and 3,000 further steps on 96 GPUs. Stage II runs 22,000 steps on 64 GPUs with a global batch of 64. Consistency distillation runs 1,050 steps, and distribution matching distillation runs 900 iterations (180 generator updates). Both use 32 GPUs and a global batch of 64. Appendix~\ref{sec:vg_appendix_impl} lists optimizers, learning rates and compute.

\subsection{Main Results}
\label{sec:vg_main}

Table~\ref{tab:vg_main} summarizes the four models. Table~\ref{tab:vg_delta} compares each of them case by case with the block-causal teacher. With 4 denoising forwards per chunk against 80, both distilled generators exceed their teacher in full-frame PSNR. \XB gains 0.54 dB and is better on 69 of 99 cases. \DA gains 0.45 dB and is better on 63 cases. The two generators also improve the dynamic regions by 0.40 and 0.36 dB and the hand region by 1.23 and 0.75 dB.

\DA reaches the lowest keypoint error of all models, 0.075. Its causal teacher reaches 0.086, and \DA is lower on 23 of 30 cases. The bidirectional model reaches 0.077. This model denoises the whole clip jointly with 80 forwards and gives the highest full-frame and dynamic-region PSNR. Distribution matching uses it as the critic and moves the generator toward it.

The gains hold across embodiments (Table~\ref{tab:vg_groups} and Figure~\ref{fig:vg_dots}). On the robot benchmarks, which use the three-view canvas, \DA improves on its teacher by 1.03 dB. It reaches 24.03 dB there, within 0.5 dB of the bidirectional model. Its median gain is positive in every group: human video, robot benchmarks, further robot sources and humanoids.

\begin{figure}[t]
  \centering
  \includegraphics[width=\linewidth]{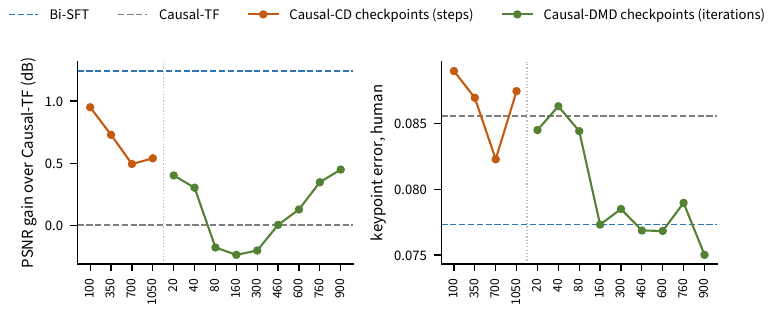}
  \caption{\textbf{Intermediate checkpoints of the two distillation stages.} Left: median per-case full-frame PSNR gain over \CH on the 99 cases. Right: hand keypoint error on the 30 human cases. Dashed lines mark \SJ and \CH.}
  \label{fig:vg_progress}
\end{figure}

\begin{figure}[!t]
  \centering
  \begingroup
  \newlength{\vgqsidewidth}
  \newlength{\vgqcolwidth}
  \newlength{\vgqhumanheight}
  \newlength{\vgqrobotheight}
  \setlength{\vgqsidewidth}{0.127\linewidth}
  \setlength{\vgqcolwidth}{0.167\linewidth}
  \setlength{\vgqhumanheight}{0.576923\vgqcolwidth}
  \setlength{\vgqrobotheight}{0.884615\vgqcolwidth}
  \setlength{\tabcolsep}{0pt}
  \definecolor{vgqbadgecolor}{HTML}{172234}
  \newcommand{\vgqhead}[1]{\makebox[\vgqcolwidth]{\figtext{\shortstack{#1}}}}
  \newcommand{\vgqsmall}[1]{{\sffamily\fontsize{7}{8.4}\selectfont #1}}
  \newcommand{\vgqrow}[5]{\makebox[\vgqsidewidth][l]{%
    \raisebox{\dimexpr .5#1-.5\height\relax}[0pt][0pt]{%
      \vgqsmall{\shortstack[l]{\textbf{#2}\\[2pt]\##3\\[2pt]Margin #4\,dB\\[1pt]Pairwise #5}}}}}
  \newcommand{\vgqtile}[4]{\includegraphics[width=\vgqcolwidth,viewport={#2 0 #3 #4},clip]{#1}}
  \newcommand{\vgqpred}[6]{%
    \vgqtile{#1}{#2}{#3}{#4}%
    \llap{\makebox[\vgqcolwidth][l]{\hspace{1.5pt}%
      \raisebox{\dimexpr #5-10pt\relax}[0pt][0pt]{%
        \begingroup\setlength{\fboxsep}{1.3pt}%
        \colorbox{vgqbadgecolor}{\color{white}\vgqsmall{\textbf{#6\,dB}}}%
        \endgroup}}}}
  \begin{tabular}{@{}c@{\hspace{0.006\linewidth}}c@{\hspace{0.006\linewidth}}c@{\hspace{0.006\linewidth}}c@{\hspace{0.006\linewidth}}c@{\hspace{0.006\linewidth}}c@{}}
    & \vgqhead{Ground truth} & \vgqhead{\SJ\\whole clip} & \vgqhead{\CH\\80 per chunk} & \wu{\vgqhead{\XB\\4 per chunk}} & \vgqhead{\DA\\4 per chunk} \\[2pt]
    \vgqrow{\vgqhumanheight}{Human}{22}{-1.03}{15.02}
    & \vgqtile{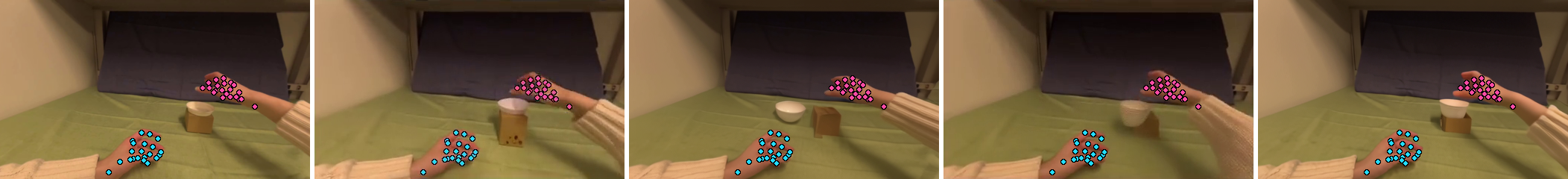}{0}{416}{240}
    & \vgqpred{figures/videogen/qual_H30_22_t50.png}{422}{838}{240}{\vgqhumanheight}{28.11}
    & \vgqpred{figures/videogen/qual_H30_22_t50.png}{844}{1260}{240}{\vgqhumanheight}{24.56}
    & \vgqpred{figures/videogen/qual_H30_22_t50.png}{1266}{1682}{240}{\vgqhumanheight}{23.66}
    & \vgqpred{figures/videogen/qual_H30_22_t50.png}{1688}{2104}{240}{\vgqhumanheight}{27.08} \\[2pt]
    \vgqrow{\vgqrobotheight}{Robot benchmark}{20}{-1.35}{29.50}
    & \vgqtile{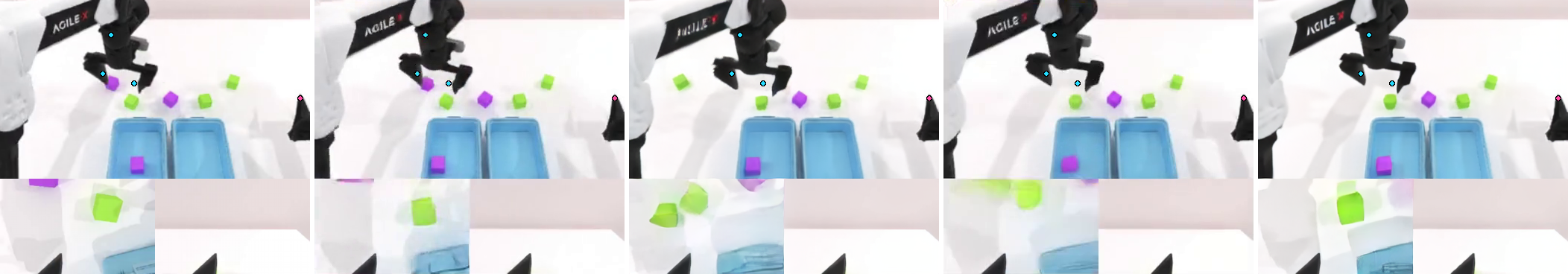}{0}{416}{368}
    & \vgqpred{figures/videogen/qual_R30_20_t50.png}{422}{838}{368}{\vgqrobotheight}{22.40}
    & \vgqpred{figures/videogen/qual_R30_20_t50.png}{844}{1260}{368}{\vgqrobotheight}{16.90}
    & \vgqpred{figures/videogen/qual_R30_20_t50.png}{1266}{1682}{368}{\vgqrobotheight}{17.86}
    & \vgqpred{figures/videogen/qual_R30_20_t50.png}{1688}{2104}{368}{\vgqrobotheight}{21.05} \\[2pt]
    \vgqrow{\vgqrobotheight}{Further source}{03}{-2.35}{32.89}
    & \vgqtile{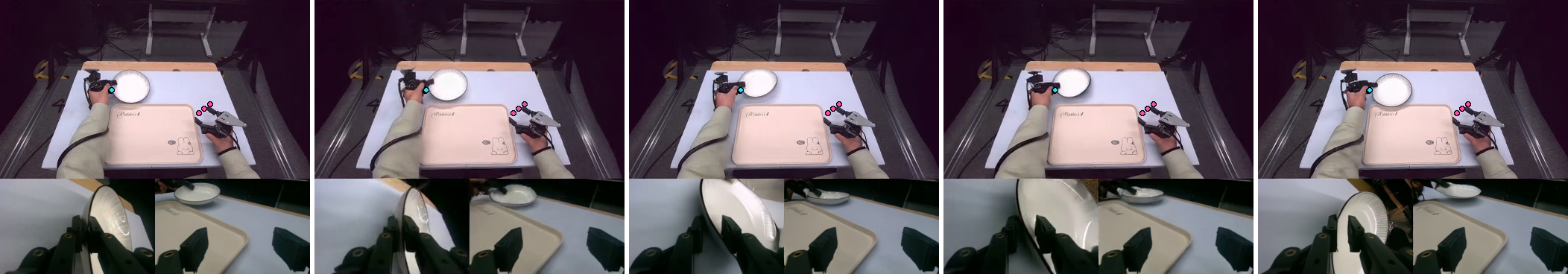}{0}{416}{368}
    & \vgqpred{figures/videogen/qual_SF33_3_t50.png}{422}{838}{368}{\vgqrobotheight}{21.91}
    & \vgqpred{figures/videogen/qual_SF33_3_t50.png}{844}{1260}{368}{\vgqrobotheight}{17.55}
    & \vgqpred{figures/videogen/qual_SF33_3_t50.png}{1266}{1682}{368}{\vgqrobotheight}{18.03}
    & \vgqpred{figures/videogen/qual_SF33_3_t50.png}{1688}{2104}{368}{\vgqrobotheight}{19.56} \\
  \end{tabular}
  \endgroup
  \caption{\textbf{Frame 50 (2.08 s) of three selected held-out cases.}
    Dots are the keypoints given to the model.
    The robot cases use the three-view canvas, with the head camera on top and two wrist cameras below.
    Insets show single-frame PSNR (dB) versus ground truth.
    All scores omit pixels around input keypoints.
    Margin is the PSNR difference between Causal-DMD and the highest-scoring other model before rounding.
    Pairwise is the mean RGB RMSE across the six pairs of models on a 0--255 scale.}
  \label{fig:vg_qual}
\end{figure}

\subsection{Comparison with Cosmos3}
\label{sec:vg_cosmos}

We compare with Cosmos3 Nano and Super, two models of the Cosmos world foundation model family~\wu{\citep{nvidia2026cosmos3}}, on the 30 human cases (Table~\ref{tab:vg_cosmos_kp} and Figure~\ref{fig:vg_cosmos}). All models use the same cases, windows, 40 evaluated frames and annotated keypoints. Cosmos3 receives the hand motion as a 57-dimensional hand action, and our models receive it as the keypoint heatmaps of Section~\ref{sec:vg_cond}. \DA reaches a keypoint error of 0.075, against 0.230 for Nano and 0.245 for Super, and is lower than both on all 30 cases. Its per-case error lies between 0.045 and 0.111, while Nano and Super exceed 0.15 on 25 cases each (Figure~\ref{fig:vg_cosmos}, top). \wu{An earlier checkpoint trained before keypoint conditioning reaches 0.279, as shown in Table~\ref{tab:vg_cosmos_kp}.}
\wu{Both Bi-SFT and Causal-DMD achieve substantially lower
median hand keypoint errors than Cosmos3 Nano and Super,
as well as the earlier checkpoint without keypoint conditioning. These results support the use of explicit keypoint conditioning for accurate action following, with strong controllability preserved in our four-step causal generator.}
Appendix~\ref{sec:vg_appendix_rounds} adds two earlier comparison rounds on whole-frame PSNR and on reading actions back from video.

\subsection{Analysis of the Distillation Stages}
\label{sec:vg_progress}

\paragraph{Training dynamics.} Figure~\ref{fig:vg_progress} evaluates intermediate checkpoints of both stages. Consistency distillation reaches its largest full-frame gain over the teacher early: $+0.95$ dB after 100 steps, better on 77 of 99 cases. From step 700 on, the gain stays near $+0.5$ dB.

Distribution matching keeps this level for the first 40 iterations. Between iterations 80 and 300 the gain lies between $-0.24$ and $-0.18$ dB. It then rises to $+0.35$ dB at iteration 760 and $+0.45$ dB at iteration 900. The keypoint error drops from 0.085 after 20 iterations to 0.077 after 160, below the causal teacher. It stays between 0.077 and 0.079 up to iteration 760 and reaches 0.075 at iteration 900.

\subsection{Qualitative Results}
\label{sec:vg_qual}

\wu{Figure~\ref{fig:vg_qual} shows ground truth and the predictions of \SJ, \CH, \XB and \DA.} The comparisons show frame 50 (2.08 s) and report single-frame PSNR against ground truth.
Appendix~\ref{sec:vg_qual_appendix} shows additional cases at frames 50 and 80.

\section{Conclusion}
\label{sec:vg_conclusion}

We presented a recipe for an action-conditioned video world model that learns from human and robot video and generates in a streaming manner. Actions enter the model as camera geometry and manipulator keypoints, which take the same form for every embodiment. A 30B mixture-of-experts transformer learns from twelve source groups on one canvas design. 
\wu{A block-causal teacher is trained from the same pretrained initialization as the bidirectional reference. Consistency distillation followed by distribution matching against this reference yields a generator with four denoising forwards per chunk.}
On 99 held-out cases, the final generator exceeds its 40-step causal teacher by \wu{a median per-case gain of 0.45 dB} in full-frame PSNR. 
On the human domain evaluation, \methodname{}'s hand keypoint error is 0.075, \wu{the lowest reported median among our evaluated models}, against 0.230 for Cosmos3 Nano and 0.245 for Cosmos3 Super.

\clearpage
\printbibliography

\clearpage
\appendix
\section{Implementation Details}
\label{sec:vg_appendix_impl}

\begin{table}[h]
  \centering
  \caption{\textbf{Training configuration.} The two numbers of the bidirectional stage refer to its two phases. GPU-hours are measured on 80GB GPUs from job start and end times.}
  \label{tab:vg_config}
  \small
  \begin{tabular}{@{}lllllll@{}}
    \toprule
    Stage & Model & Init & GPUs & Batch & Steps & GPU-h \\
    \midrule
    Bidirectional training & \SJ & Init & 32 / 96 & 64 / 96 & 3,000 + 3,000 & 1,370 \\
    Teacher forcing & \CH & Init & 64 & 64 & 22,000 & 5,300 \\
    Consistency distillation & \XB & \CH & 32 & 64 & 1,050 & 430 \\
    Distribution matching & \DA & \XB EMA & 32 & 64 & 900 iter. & 2,300 \\
    \bottomrule
  \end{tabular}
\end{table}

All stages use AdamW. Bidirectional training uses a learning rate of $10^{-5}$ with 50 warmup steps. Teacher forcing uses a learning rate of $10^{-5}$, $\beta=(0.9,0.95)$ and gradient clipping at norm 1.0. Both distillation stages use $\beta=(0,0.999)$, weight decay 0.01 and gradient clipping at norm 10. Consistency distillation uses a learning rate of $2\cdot10^{-6}$. Distribution matching uses $2\cdot10^{-6}$ for the generator and $4\cdot10^{-7}$ for the fake score.

The keypoint injector uses ten times the learning rate of the backbone in all stages that train it. Measured step times are 13.7 s and 12.5 s for the two bidirectional phases and 13.0 to 14.0 s for teacher forcing. A consistency distillation step takes about 46 s. A distribution matching iteration takes about 240 s (median) when it updates the fake score alone. It takes 335 to 575 s when it also updates the generator.

\section{Earlier Comparison Rounds}
\label{sec:vg_appendix_rounds}

\begin{table}[h]
  \centering
  \caption{\textbf{Earlier comparison rounds with Cosmos3.} a2v: video generated from actions, whole-frame PSNR. v2a: actions read back from video, position error in cm (end effector in round 1, wrist in round 2). ``First frame'' repeats the first frame for the whole clip. Both rounds use earlier checkpoints of our bidirectional model.}
  \label{tab:vg_cosmos_rounds}
  \small
  \setlength{\tabcolsep}{4pt}
  \begin{tabular}{@{}llcc@{}}
    \toprule
    Round & Cases & \shortstack{a2v PSNR\\ours / Nano / Super / first frame} & \shortstack{v2a error (cm)\\ours / Nano / Super} \\
    \midrule
    1 & 42 robot (7 embodiments $\times$ 6) & 17.65 / 14.60 / 14.70 / 15.60 & 2.03 / 8.52 / 8.90 \\
    2 & 30 human & 16.66 / 15.30 / 15.14 / 15.62 & 4.05 / 5.18 / 4.97 \\
    \bottomrule
  \end{tabular}
\end{table}

Two earlier rounds compared earlier checkpoints of our bidirectional model with Cosmos3 (Table~\ref{tab:vg_cosmos_rounds}). They measure whole-frame PSNR and the error of actions read back from video. In round 1, PSNR uses 37 of the even frames. Our model is better than Nano on 37 of 42 cases and better than Super on 36. In round 2, frames are selected as in Section~\ref{sec:vg_cosmos}, PSNR is a mean and the action error is a median. Our model is better than Nano on 22 of 30 cases and better than Super on 21.

These rounds select frames and decode the ground truth with their own settings, so their numbers are comparable within each round.

\clearpage
\section{Additional Qualitative Results}
\label{sec:vg_qual_appendix}

Figures~\ref{fig:vg_qual_appendix} and~\ref{fig:vg_qual_more} show selected held-out cases.
The insets show single-frame PSNR. Margin and pairwise RMSE follow Figure~\ref{fig:vg_qual}.

\begingroup
  \newlength{\vgqasidewidth}
  \newlength{\vgqacolwidth}
  \newlength{\vgqahumanheight}
  \newlength{\vgqarobotheight}
  \setlength{\vgqasidewidth}{0.127\linewidth}
  \setlength{\vgqacolwidth}{0.167\linewidth}
  \setlength{\vgqahumanheight}{0.576923\vgqacolwidth}
  \setlength{\vgqarobotheight}{0.884615\vgqacolwidth}
  \setlength{\tabcolsep}{0pt}
  \definecolor{vgqabadgecolor}{HTML}{172234}
  \newcommand{\vgqahead}[1]{\makebox[\vgqacolwidth]{\figtext{\shortstack{#1}}}}
  \newcommand{\vgqasmall}[1]{{\sffamily\fontsize{7}{8.4}\selectfont #1}}
  \newcommand{\vgqarow}[5]{\makebox[\vgqasidewidth][l]{%
    \raisebox{\dimexpr .5#1-.5\height\relax}[0pt][0pt]{%
      \vgqasmall{\shortstack[l]{\textbf{#2}\\[2pt]\##3\\[2pt]Margin #4\,dB\\[1pt]Pairwise #5}}}}}
  \newcommand{\vgqatile}[4]{\includegraphics[width=\vgqacolwidth,viewport={#2 0 #3 #4},clip]{#1}}
  \newcommand{\vgqapred}[7]{%
    \vgqatile{#1}{#2}{#3}{#4}%
    \llap{\makebox[\vgqacolwidth][l]{\hspace{#7}%
      \raisebox{\dimexpr #5-10pt\relax}[0pt][0pt]{%
        \begingroup\setlength{\fboxsep}{1.3pt}%
        \colorbox{vgqabadgecolor}{\color{white}\vgqasmall{\textbf{#6\,dB}}}%
        \endgroup}}}}
  \newcommand{\vgqaframe}[1]{\makebox[\vgqasidewidth][l]{\vgqasmall{\textbf{Frame #1}}}}

\noindent\begin{minipage}{\linewidth}
  \centering
  \begin{tabular}{@{}c@{\hspace{0.006\linewidth}}c@{\hspace{0.006\linewidth}}c@{\hspace{0.006\linewidth}}c@{\hspace{0.006\linewidth}}c@{\hspace{0.006\linewidth}}c@{}}
    \vgqaframe{50} & \vgqahead{Ground truth} & \vgqahead{\SJ\\whole clip} & \vgqahead{\CH\\80 per chunk} & \wu{\vgqahead{\XB\\4 per chunk}} & \vgqahead{\DA\\4 per chunk} \\[2pt]
    \vgqarow{\vgqahumanheight}{Human}{28}{-0.42}{36.16}
    & \vgqatile{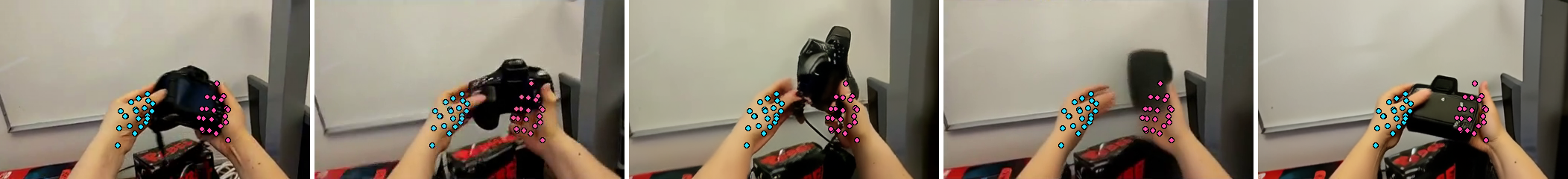}{0}{416}{240}
    & \vgqapred{figures/videogen/qual_H30_28_t50.png}{422}{838}{240}{\vgqahumanheight}{17.78}{1.5pt}
    & \vgqapred{figures/videogen/qual_H30_28_t50.png}{844}{1260}{240}{\vgqahumanheight}{15.62}{1.5pt}
    & \vgqapred{figures/videogen/qual_H30_28_t50.png}{1266}{1682}{240}{\vgqahumanheight}{16.33}{1.5pt}
    & \vgqapred{figures/videogen/qual_H30_28_t50.png}{1688}{2104}{240}{\vgqahumanheight}{17.36}{1.5pt} \\[4pt]
    \vgqarow{\vgqarobotheight}{Robot benchmark}{13}{-0.80}{14.15}
    & \vgqatile{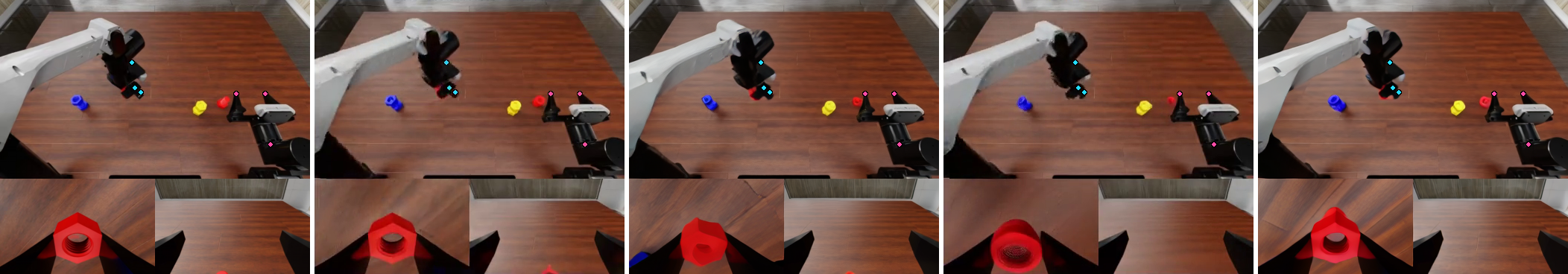}{0}{416}{368}
    & \vgqapred{figures/videogen/qual_R30_13_t50.png}{422}{838}{368}{\vgqarobotheight}{28.55}{1.5pt}
    & \vgqapred{figures/videogen/qual_R30_13_t50.png}{844}{1260}{368}{\vgqarobotheight}{24.15}{1.5pt}
    & \vgqapred{figures/videogen/qual_R30_13_t50.png}{1266}{1682}{368}{\vgqarobotheight}{23.12}{1.5pt}
    & \vgqapred{figures/videogen/qual_R30_13_t50.png}{1688}{2104}{368}{\vgqarobotheight}{27.75}{1.5pt} \\[4pt]
    \vgqarow{\vgqarobotheight}{Further source}{17}{-3.04}{21.12}
    & \vgqatile{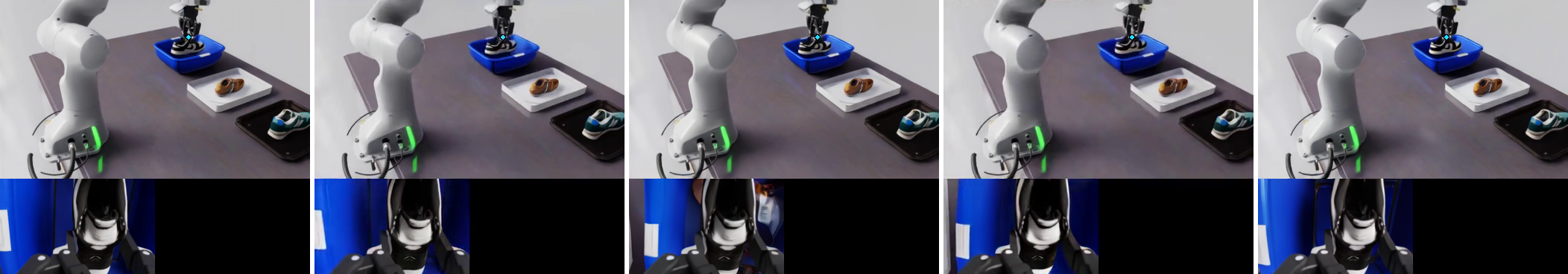}{0}{416}{368}
    & \vgqapred{figures/videogen/qual_SF33_17_t50.png}{422}{838}{368}{\vgqarobotheight}{28.95}{1.5pt}
    & \vgqapred{figures/videogen/qual_SF33_17_t50.png}{844}{1260}{368}{\vgqarobotheight}{19.85}{1.5pt}
    & \vgqapred{figures/videogen/qual_SF33_17_t50.png}{1266}{1682}{368}{\vgqarobotheight}{21.05}{1.5pt}
    & \vgqapred{figures/videogen/qual_SF33_17_t50.png}{1688}{2104}{368}{\vgqarobotheight}{25.91}{1.5pt} \\
    \noalign{\vskip 8pt}
    \vgqaframe{80} & & & & & \\[3pt]
    \vgqarow{\vgqahumanheight}{Human}{05}{-0.24}{43.53}
    & \vgqatile{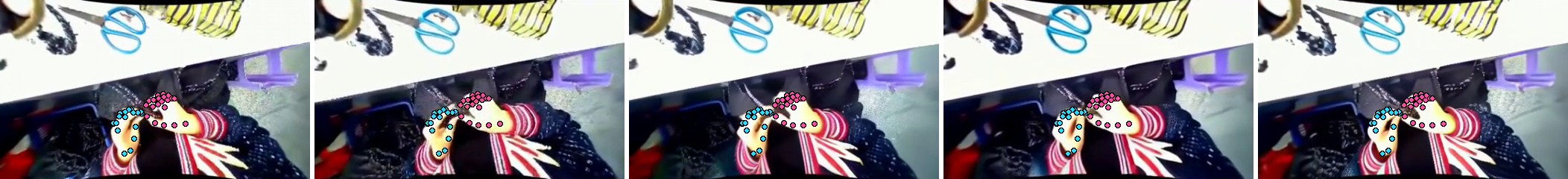}{0}{416}{240}
    & \vgqapred{figures/videogen/qual_H30_5_t80.png}{422}{838}{240}{\vgqahumanheight}{16.64}{1.5pt}
    & \vgqapred{figures/videogen/qual_H30_5_t80.png}{844}{1260}{240}{\vgqahumanheight}{14.88}{1.5pt}
    & \vgqapred{figures/videogen/qual_H30_5_t80.png}{1266}{1682}{240}{\vgqahumanheight}{15.17}{1.5pt}
    & \vgqapred{figures/videogen/qual_H30_5_t80.png}{1688}{2104}{240}{\vgqahumanheight}{16.39}{1.5pt} \\[4pt]
    \vgqarow{\vgqarobotheight}{Robot benchmark}{08}{+0.81}{15.22}
    & \vgqatile{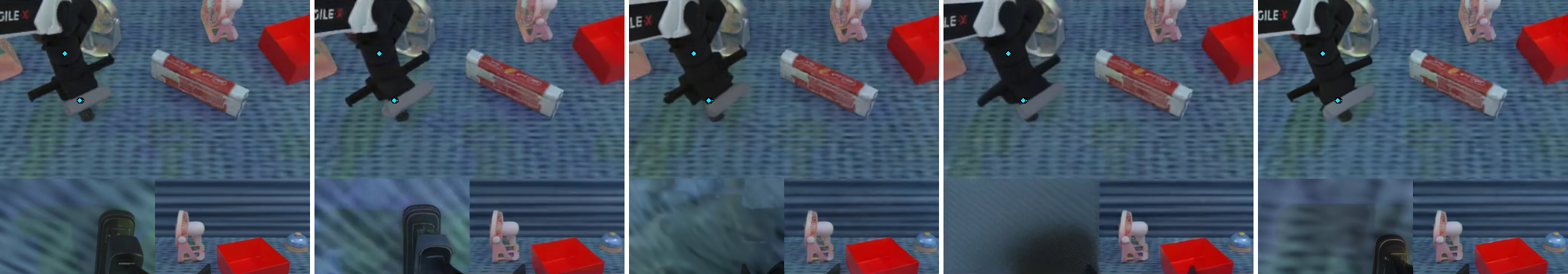}{0}{416}{368}
    & \vgqapred{figures/videogen/qual_R30_8_t80.png}{422}{838}{368}{\vgqarobotheight}{26.51}{1.5pt}
    & \vgqapred{figures/videogen/qual_R30_8_t80.png}{844}{1260}{368}{\vgqarobotheight}{23.78}{1.5pt}
    & \vgqapred{figures/videogen/qual_R30_8_t80.png}{1266}{1682}{368}{\vgqarobotheight}{24.37}{1.5pt}
    & \vgqapred{figures/videogen/qual_R30_8_t80.png}{1688}{2104}{368}{\vgqarobotheight}{27.31}{1.5pt} \\[4pt]
    \vgqarow{\vgqahumanheight}{Further source}{30}{-0.33}{15.62}
    & \vgqatile{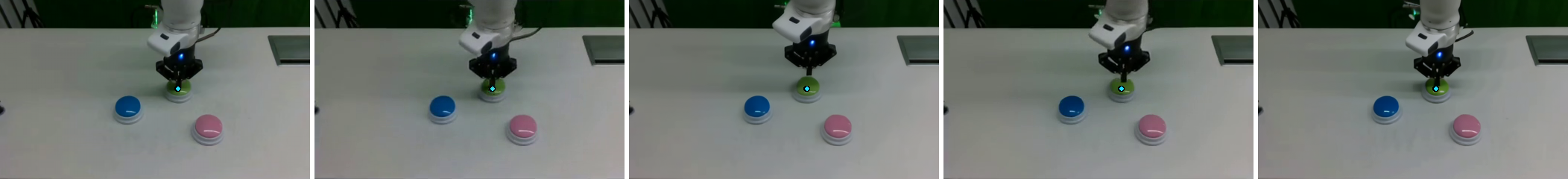}{0}{416}{240}
    & \vgqapred{figures/videogen/qual_SF33_30_t80.png}{422}{838}{240}{\vgqahumanheight}{29.73}{1.5pt}
    & \vgqapred{figures/videogen/qual_SF33_30_t80.png}{844}{1260}{240}{\vgqahumanheight}{22.48}{1.5pt}
    & \vgqapred{figures/videogen/qual_SF33_30_t80.png}{1266}{1682}{240}{\vgqahumanheight}{24.75}{1.5pt}
    & \vgqapred{figures/videogen/qual_SF33_30_t80.png}{1688}{2104}{240}{\vgqahumanheight}{29.40}{1.5pt} \\[4pt]
    \vgqarow{\vgqahumanheight}{Humanoid}{01}{+1.41}{46.15}
    & \vgqatile{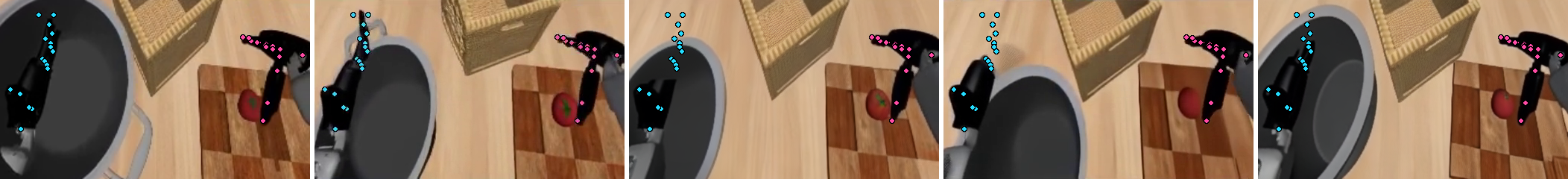}{0}{416}{240}
    & \vgqapred{figures/videogen/qual_GR1_unified_1_t80.png}{422}{838}{240}{\vgqahumanheight}{13.15}{17pt}
    & \vgqapred{figures/videogen/qual_GR1_unified_1_t80.png}{844}{1260}{240}{\vgqahumanheight}{12.65}{17pt}
    & \vgqapred{figures/videogen/qual_GR1_unified_1_t80.png}{1266}{1682}{240}{\vgqahumanheight}{12.02}{17pt}
    & \vgqapred{figures/videogen/qual_GR1_unified_1_t80.png}{1688}{2104}{240}{\vgqahumanheight}{14.56}{17pt} \\
  \end{tabular}
  \captionof{figure}{\textbf{Additional qualitative comparisons.}
  The upper block shows frame 50 (2.08 s), and the lower block shows frame 80 (3.33 s).
  The black pane marks the unavailable right wrist view in the last row of the upper block.
  Dots mark the model inputs.}
  \label{fig:vg_qual_appendix}
\end{minipage}

\clearpage
\noindent\begin{minipage}{\linewidth}
  \centering
  \begin{tabular}{@{}c@{\hspace{0.006\linewidth}}c@{\hspace{0.006\linewidth}}c@{\hspace{0.006\linewidth}}c@{\hspace{0.006\linewidth}}c@{\hspace{0.006\linewidth}}c@{}}
    \vgqaframe{50} & \vgqahead{Ground truth} & \vgqahead{\SJ\\whole clip} & \vgqahead{\CH\\80 per chunk} & \wu{\vgqahead{\XB\\4 per chunk}} & \vgqahead{\DA\\4 per chunk} \\[2pt]
    \vgqarow{\vgqahumanheight}{Human}{11}{+0.81}{30.31}
    & \vgqatile{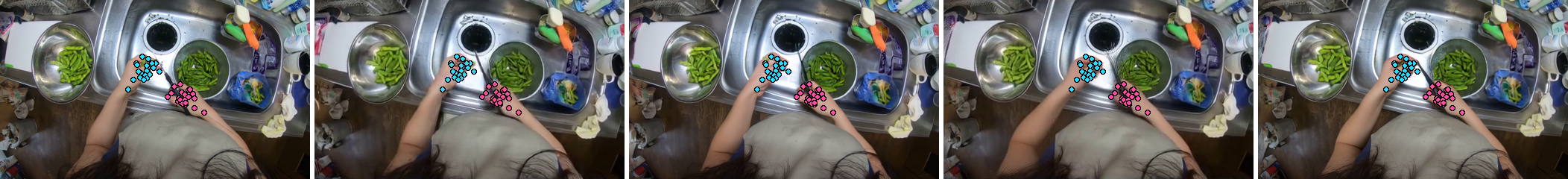}{0}{416}{240}
    & \vgqapred{figures/videogen/qual_H30_11_t50.png}{422}{838}{240}{\vgqahumanheight}{19.31}{1.5pt}
    & \vgqapred{figures/videogen/qual_H30_11_t50.png}{844}{1260}{240}{\vgqahumanheight}{18.40}{1.5pt}
    & \vgqapred{figures/videogen/qual_H30_11_t50.png}{1266}{1682}{240}{\vgqahumanheight}{18.74}{1.5pt}
    & \vgqapred{figures/videogen/qual_H30_11_t50.png}{1688}{2104}{240}{\vgqahumanheight}{20.11}{1.5pt} \\[4pt]
    \vgqarow{\vgqarobotheight}{Robot benchmark}{25}{-2.61}{24.54}
    & \vgqatile{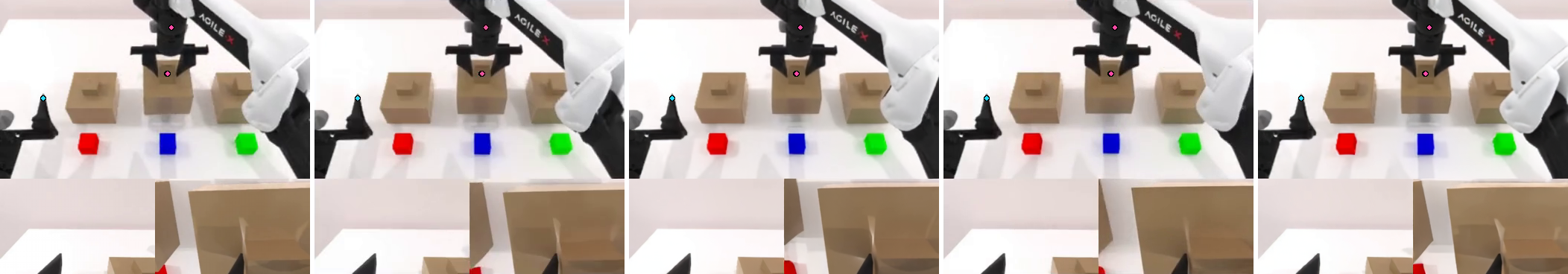}{0}{416}{368}
    & \vgqapred{figures/videogen/qual_R30_25_t50.png}{422}{838}{368}{\vgqarobotheight}{27.09}{1.5pt}
    & \vgqapred{figures/videogen/qual_R30_25_t50.png}{844}{1260}{368}{\vgqarobotheight}{18.94}{1.5pt}
    & \vgqapred{figures/videogen/qual_R30_25_t50.png}{1266}{1682}{368}{\vgqarobotheight}{18.21}{1.5pt}
    & \vgqapred{figures/videogen/qual_R30_25_t50.png}{1688}{2104}{368}{\vgqarobotheight}{24.48}{1.5pt} \\[4pt]
    \vgqarow{\vgqarobotheight}{Further source}{14}{+1.20}{44.35}
    & \vgqatile{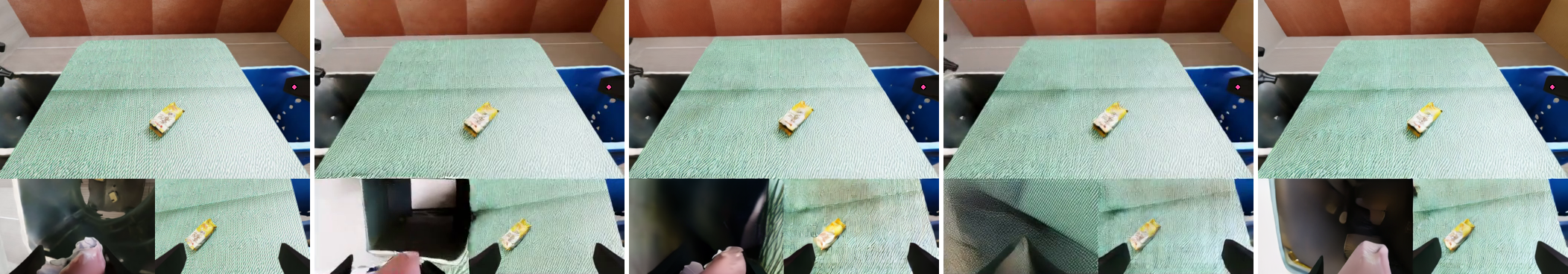}{0}{416}{368}
    & \vgqapred{figures/videogen/qual_SF33_14_t50.png}{422}{838}{368}{\vgqarobotheight}{16.04}{1.5pt}
    & \vgqapred{figures/videogen/qual_SF33_14_t50.png}{844}{1260}{368}{\vgqarobotheight}{16.61}{1.5pt}
    & \vgqapred{figures/videogen/qual_SF33_14_t50.png}{1266}{1682}{368}{\vgqarobotheight}{16.54}{1.5pt}
    & \vgqapred{figures/videogen/qual_SF33_14_t50.png}{1688}{2104}{368}{\vgqarobotheight}{17.80}{1.5pt} \\[4pt]
    \vgqarow{\vgqahumanheight}{Humanoid}{01}{+0.87}{18.43}
    & \vgqatile{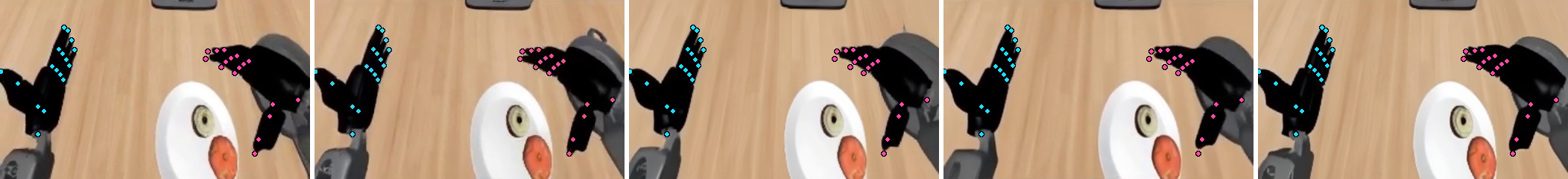}{0}{416}{240}
    & \vgqapred{figures/videogen/qual_GR1_arms_waist_1_t50.png}{422}{838}{240}{\vgqahumanheight}{23.71}{24pt}
    & \vgqapred{figures/videogen/qual_GR1_arms_waist_1_t50.png}{844}{1260}{240}{\vgqahumanheight}{22.87}{24pt}
    & \vgqapred{figures/videogen/qual_GR1_arms_waist_1_t50.png}{1266}{1682}{240}{\vgqahumanheight}{23.21}{24pt}
    & \vgqapred{figures/videogen/qual_GR1_arms_waist_1_t50.png}{1688}{2104}{240}{\vgqahumanheight}{24.57}{24pt} \\
    \noalign{\vskip 8pt}
    \vgqaframe{80} & & & & & \\[3pt]
    \vgqarow{\vgqahumanheight}{Human}{17}{+0.81}{27.58}
    & \vgqatile{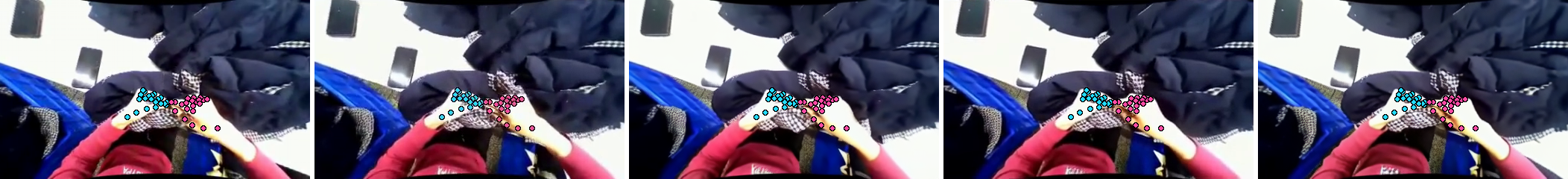}{0}{416}{240}
    & \vgqapred{figures/videogen/qual_H30_17_t80.png}{422}{838}{240}{\vgqahumanheight}{19.33}{1.5pt}
    & \vgqapred{figures/videogen/qual_H30_17_t80.png}{844}{1260}{240}{\vgqahumanheight}{18.20}{1.5pt}
    & \vgqapred{figures/videogen/qual_H30_17_t80.png}{1266}{1682}{240}{\vgqahumanheight}{19.03}{1.5pt}
    & \vgqapred{figures/videogen/qual_H30_17_t80.png}{1688}{2104}{240}{\vgqahumanheight}{20.14}{1.5pt} \\[4pt]
    \vgqarow{\vgqarobotheight}{Robot benchmark}{29}{+1.73}{32.78}
    & \vgqatile{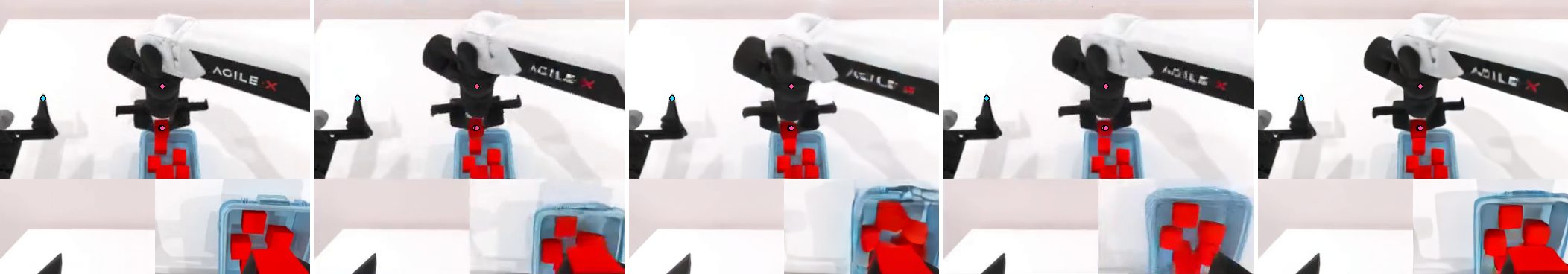}{0}{416}{368}
    & \vgqapred{figures/videogen/qual_R30_29_t80.png}{422}{838}{368}{\vgqarobotheight}{20.32}{1.5pt}
    & \vgqapred{figures/videogen/qual_R30_29_t80.png}{844}{1260}{368}{\vgqarobotheight}{19.01}{1.5pt}
    & \vgqapred{figures/videogen/qual_R30_29_t80.png}{1266}{1682}{368}{\vgqarobotheight}{17.81}{1.5pt}
    & \vgqapred{figures/videogen/qual_R30_29_t80.png}{1688}{2104}{368}{\vgqarobotheight}{22.05}{1.5pt} \\[4pt]
    \vgqarow{\vgqahumanheight}{Further source}{31}{-2.70}{26.51}
    & \vgqatile{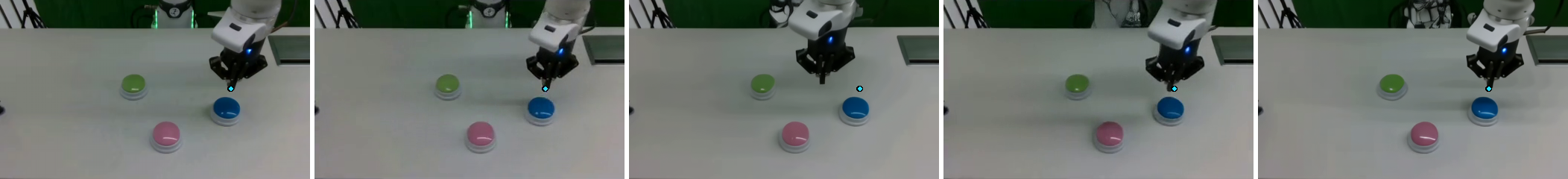}{0}{416}{240}
    & \vgqapred{figures/videogen/qual_SF33_31_t80.png}{422}{838}{240}{\vgqahumanheight}{26.95}{1.5pt}
    & \vgqapred{figures/videogen/qual_SF33_31_t80.png}{844}{1260}{240}{\vgqahumanheight}{17.10}{1.5pt}
    & \vgqapred{figures/videogen/qual_SF33_31_t80.png}{1266}{1682}{240}{\vgqahumanheight}{22.35}{1.5pt}
    & \vgqapred{figures/videogen/qual_SF33_31_t80.png}{1688}{2104}{240}{\vgqahumanheight}{24.26}{1.5pt} \\[4pt]
    \vgqarow{\vgqahumanheight}{Humanoid}{02}{-1.23}{21.37}
    & \vgqatile{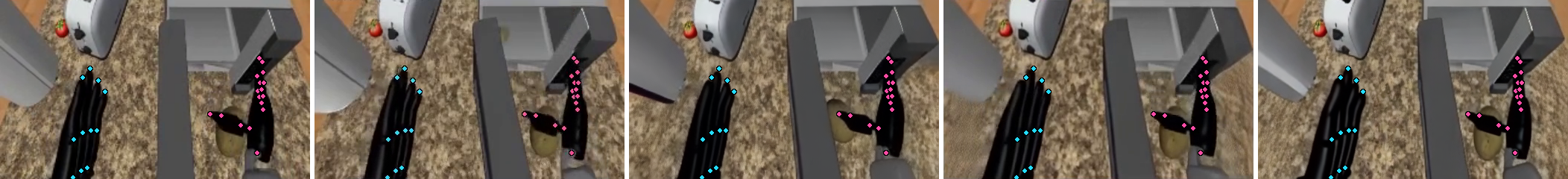}{0}{416}{240}
    & \vgqapred{figures/videogen/qual_GR1_arms_waist_2_t80.png}{422}{838}{240}{\vgqahumanheight}{22.70}{1.5pt}
    & \vgqapred{figures/videogen/qual_GR1_arms_waist_2_t80.png}{844}{1260}{240}{\vgqahumanheight}{20.03}{1.5pt}
    & \vgqapred{figures/videogen/qual_GR1_arms_waist_2_t80.png}{1266}{1682}{240}{\vgqahumanheight}{20.92}{1.5pt}
    & \vgqapred{figures/videogen/qual_GR1_arms_waist_2_t80.png}{1688}{2104}{240}{\vgqahumanheight}{21.47}{1.5pt} \\
  \end{tabular}
  \captionof{figure}{\textbf{Further qualitative comparisons.}
  The upper block shows frame 50 (2.08 s), and the lower block shows frame 80 (3.33 s).
  Dots mark the model inputs.
  In these selected cases, Causal-DMD has higher PSNR than Causal-TF and Causal-CD at the displayed frames and over the full 81-frame clips.}
  \label{fig:vg_qual_more}
\end{minipage}
\endgroup

\end{document}